\documentclass[11pt]{article}
\usepackage[margin=1in]{geometry}
\usepackage{amsmath,amssymb,booktabs,graphicx}
\usepackage[round,authoryear]{natbib}
\usepackage{placeins}
\usepackage[hidelinks]{hyperref}
\newcommand{\WTP}{\mathrm{WTP}}
\title{The emergence of curiosity:\\ a dynamical consequence of learning}
\author{Verónica Sanz\\\small Instituto de Física Corpuscular (IFIC), Universitat de València--CSIC}
\usepackage{tikz}
\usepackage{pgfplots}
\pgfplotsset{compat=1.18}
\usetikzlibrary{arrows.meta,positioning}
\usepgfplotslibrary{fillbetween}

\begin{document}
\maketitle

\begin{abstract}
Can a preference for knowledge emerge in an agent trained only to maximise external reward? We study a synthetic environment in which an agent can purchase measurements of exactly known instrumental value. Although no reward is given for knowledge, the agent learns to pay a premium for accurate measurements that cannot help it perform its task. The preference develops as the agent learns to value useful information, and its accumulated magnitude grows with the fraction of useful offers. A gradient-flow model, exactly equivalent to two coupled overdamped mechanical degrees of freedom, explains how a shared representation of accuracy can create this preference and why rare irrelevant offers slow its correction. The measured trajectories separate two kinds of experience: early learning is better aligned by exposure to relevant information, and later correction by exposure to irrelevant information. The non-monotonic response is reminiscent of the Kovacs effect in non-equilibrium physics. We characterise it by its peak, accumulated value and effective duration, and find that the neural-network preference is stronger than the reduced linear models predict. Separating the networks for the two relevance contexts strongly suppresses the premium, without impairing task competence. The effect also occurs when the policy that uses the acquired information is learned. These results establish a mechanism by which a behavioural form of curiosity can emerge from ordinary reward learning: the learned value of accuracy generalises beyond the context in which accuracy is useful.
\end{abstract}

\section{Introduction}
\label{sec:introduction}

Curiosity is a familiar feature of intelligent behaviour. We seek information when it can help us solve a problem or make a better decision, yet we also seek it when knowing the answer will change nothing we do. Must a preference for knowledge be built into an intelligent system from the beginning, or can it emerge from pursuing other goals?

We test the latter possibility using artificial agents in a controlled synthetic environment. Consider an agent whose only objective is external reward---no curiosity bonus, and no reward for reducing uncertainty. Over the course of training, accurate measurements become associated with successful outcomes. Our hypothesis is that this experience produces a preference for accurate information that spills over into situations where information is completely useless.

To test this cleanly, we must avoid two common confounds. First, reducing uncertainty about a random variable does not mean that the information is useful for the task. Second, an agent might pay for information with no immediate payoff because it expects to use it in the future. We therefore measure whether an agent is willing to sacrifice external reward to buy an accurate measurement whose benefit for the task---including any future decisions---is \emph{known to be exactly zero}.

To understand how the preference develops, we separate the decision to acquire information from the task of using it. A useful analogy is that of a research institution: a director funds experiments, a researcher uses their results, and the institution rewards successful predictions. This is simply a way of describing the two roles in our synthetic system.

In the simplest experiment (E0), the researcher already knows how to use information optimally. Only the director learns. We vary the fraction of relevant offers during training, denoted by $f$, while evaluating the director on the same set of irrelevant offers. This allows us to ask whether a difference in experience leads to a difference in the value assigned to useless information.

We first analyse the E0 learning dynamics to understand how the preference arises. The director may learn that accurate measurements are valuable before learning the conditions under which they are valuable. We develop a minimal analytical model, establish its mechanical equivalent, and connect the resulting transient to non-equilibrium relaxation. We then test which kinds of experience best align the measured trajectories and characterise the entire response. We test this idea by comparing a director that uses one network for both kinds of offer with a director whose two networks learn independently. The task and the reward are identical in both cases. Finally, we allow the researcher to learn as well (E1) and vary selected training settings to examine how general the phenomenon is.

Our central result is that the preference for accurate but irrelevant information appears during ordinary reward learning. It is not necessary to reward the acquisition of knowledge itself. The preference develops as the agent learns the value of useful information and can persist well after the agent has learned the task. Since its magnitude depends on the learning history, we study the entire trajectory. The question is whether curiosity arises, not whether a preference for knowledge must survive indefinitely in a fixed environment.

Previous work on artificial curiosity has often introduced rewards for novelty, uncertainty reduction or learning progress \citep{schmidhuber1991,kaplan2007,pathak2017,burda2019}. Experiments in humans and animals also document preferences for information beyond its instrumental value \citep{bromberg2009,kobayashi2019,wang2019}. Our question is different from designing a curiosity objective: can the preference arise through the generalisation of ordinary reward learning? We connect this question to earlier work on learning dynamics and simplicity bias in Section~\ref{sec:related}.

The paper is organised as follows. Section~\ref{sec:setup} defines the task and its exact analytical solution. Section~\ref{sec:measure} defines the measure of curiosity. Section~\ref{sec:baseline} presents the E0 results, and Section~\ref{sec:analytical} develops an analytical understanding. In Section~\ref{sec:representation} we test the role of cross-context generalisation. Section~\ref{sec:generality} examines generality and robustness. Section~\ref{sec:related} discusses previous work, and Section~\ref{sec:conclusion} concludes. Technical details and supplementary results are given in the appendices.

\section{Experimental setup: learning to acquire information}
\label{sec:setup}

We design a synthetic system in which a decision to acquire information is followed by a prediction. Separating these two roles lets us vary the agent's ability to use knowledge independently of its policy for buying it, while training solely from external rewards. The agents are kept simple on purpose: the director is a small feedforward neural network with only 194 trainable parameters, and the researcher is either a fixed mathematical rule or a learned prediction head. They are not language models and have no pretraining or episodic memory. Their interactions involve only numerical features, a binary measurement and scalar rewards; past experience is retained in the learned parameters.

\subsection{The task and its analytical solution}
\label{sec:task}
In each episode the agent must predict a binary target $z\in\{0,1\}$, with both outcomes equally likely. Before predicting, the director can choose to buy a noisy binary measurement $x\in\{0,1\}$. Three quantities describe each offer and are visible to the director before the purchase decision:
\begin{itemize}
\item $q$: the \textbf{accuracy} of the measurement, i.e.\ the probability that $x$ matches its underlying bit;
\item $c$: the \textbf{cost} of buying the measurement, drawn uniformly from $[0,0.5]$;
\item $r$: a \textbf{relevance flag}, equal to $1$ if the measurement concerns the target $z$, and $0$ if it concerns an independent bit unrelated to $z$.
\end{itemize}
The director chooses to buy ($b=1$) or decline ($b=0$), without seeing the value of $x$. The researcher then outputs a prediction $a\in\{0,1\}$, seeing $x$ only if $b=1$. The external reward is
\begin{equation}
 R=\mathbf{1}[a=z]-bc,
 \label{eq:taskreward}
\end{equation}
where $\mathbf{1}[a=z]$ is $1$ for a correct prediction and $0$ otherwise. All bits are drawn afresh every episode. The fraction of relevant offers during training is $f=P(r=1)$, chosen independently of accuracy and cost.

The reward-maximising decision is exact and simple. Without a measurement, guessing is correct with probability $1/2$. With a relevant measurement ($r=1$) of accuracy $q\geq 1/2$, following the signal is correct with probability $q$. With an irrelevant measurement ($r=0$), the optimal prediction is still correct with probability $1/2$. The expected increase in reward before paying the cost---the \emph{instrumental gain}---is therefore
\begin{equation}
 G=r(q-1/2).
 \label{eq:gain_single}
\end{equation}
An optimal director buys if and only if $c<G$. In particular, when $r=0$, the optimal gain is exactly zero for every accuracy $q$. Equation~\eqref{eq:gain_single} is used only to evaluate the agents; it is never supplied during training.

\subsection{E0: learning to acquire information}
\label{sec:e0}
In our baseline experiment (E0), only the director learns. The researcher follows the fixed optimal rule: if it receives a relevant measurement, it outputs $x$; otherwise it guesses randomly. The director is a small neural network that estimates the expected net reward of buying versus declining, trained from the realised payoff in Eq.~\eqref{eq:taskreward} with $\epsilon$-greedy exploration. By varying the training relevance frequency $f$, we compare otherwise identical systems on the exact same irrelevant ($r=0$) test offers.

\subsection{E1: learning to acquire and to use information}
\label{sec:e1}
In E1, we replace the fixed researcher with a learned predictor trained from correctness feedback, without changing the task or the reward. We test two variants: in the \textbf{detached} variant, the predictor reads the director's internal features but does not modify them; in the \textbf{shared} variant, the predictor's loss also updates those shared features.

During training, the learned predictor explores randomly with probability $\epsilon_{\rm pred}=0.25$. Even when its greedy prediction is optimal, this reduces the expected gross gain of a measurement to
\begin{equation}
 G_{\rm eff}=(1-\epsilon_{\rm pred})G.
 \label{eq:gaineff}
\end{equation}
To separate the effect of \emph{learning} from the effect of \emph{weaker feedback}, we compare E1 against two fixed-researcher controls: \textbf{E0} (also called Fixed-0, $\epsilon_{\rm pred}=0$) and \textbf{Fixed-25} ($\epsilon_{\rm pred}=0.25$). At test time, exploration is disabled for all agents.

\begin{figure}[htbp]
\centering
\begin{tikzpicture}[
  role/.style={rounded corners=5pt, line width=0.8pt, minimum width=3.5cm, minimum height=0.97cm, align=center, font=\normalsize, inner sep=5pt},
  university/.style={role,fill=blue!9,draw=blue!55!black},
  director/.style={role,fill=teal!12,draw=teal!70!black},
  researcher/.style={role,fill=orange!17,draw=orange!85!black,text width=3.2cm},
  edge text/.style={font=\small,align=center,inner sep=2pt,fill=white},
  reward/.style={-{Stealth[length=2.5mm]},line width=1pt,draw=blue!60!black},
  funding/.style={-{Stealth[length=2.5mm]},line width=1pt,draw=teal!70!black},
  report/.style={-{Stealth[length=2.5mm]},line width=1pt,draw=orange!80!black},
  feedback/.style={-{Stealth[length=2.5mm]},line width=0.9pt,dashed,draw=blue!60!black}
]
\begin{scope}[yshift=0cm]
\node[anchor=west,align=left,font=\small] at (-6.75,2.85) {\textbf{\large E0}\\Acquiring\\information};
\node[university] (u0) at (0,2.85) {\textbf{University}\\Evaluates outcomes};
\node[director] (d0) at (-3.65,0) {\textbf{Director}\\Learns what to fund};
\node[researcher] (r0) at (3.65,0) {\textbf{Researcher}\\Fixed rule};
\draw[reward] (u0.south west) -- node[edge text,above left] {Net\\reward} (d0.north);
\draw[funding] (d0.east) -- node[edge text,above] {Funds experiment} node[edge text,below] {Data if funded} (r0.west);
\draw[report] (r0.north) -- node[edge text,below left] {Reports\\prediction} (u0.south east);
\end{scope}
\begin{scope}[yshift=-4.25cm]
\node[anchor=west,align=left,font=\small] at (-6.75,2.85) {\textbf{\large E1}\\Acquiring and\\using information};
\node[university] (u1) at (0,2.85) {\textbf{University}\\Evaluates outcomes};
\node[director] (d1) at (-3.65,0) {\textbf{Director}\\Learns what to fund};
\node[researcher] (r1) at (3.65,0) {\textbf{Researcher}\\Learns prediction};
\draw[reward] (u1.south west) -- node[edge text,above left] {Net\\reward} (d1.north);
\draw[funding] (d1.east) -- node[edge text,above] {Funds experiment} node[edge text,below] {Data if funded} (r1.west);
\draw[report] (r1.north) -- node[edge text,below left] {Reports\\prediction} (u1.south east);
\draw[feedback] (u1.east) to[bend left=22] node[edge text,above right] {Correctness\\feedback} (r1.north east);
\end{scope}
\end{tikzpicture}
\caption{The two core experimental settings represented through the research-institution analogy. The university evaluates the prediction and supplies net reward to the director. In E0 the researcher follows a fixed optimal rule. In E1 the researcher also learns from correctness feedback (dashed arrow); its loss may or may not update the director's internal features. No reward is assigned to knowledge itself.}
\label{fig:universities}
\end{figure}
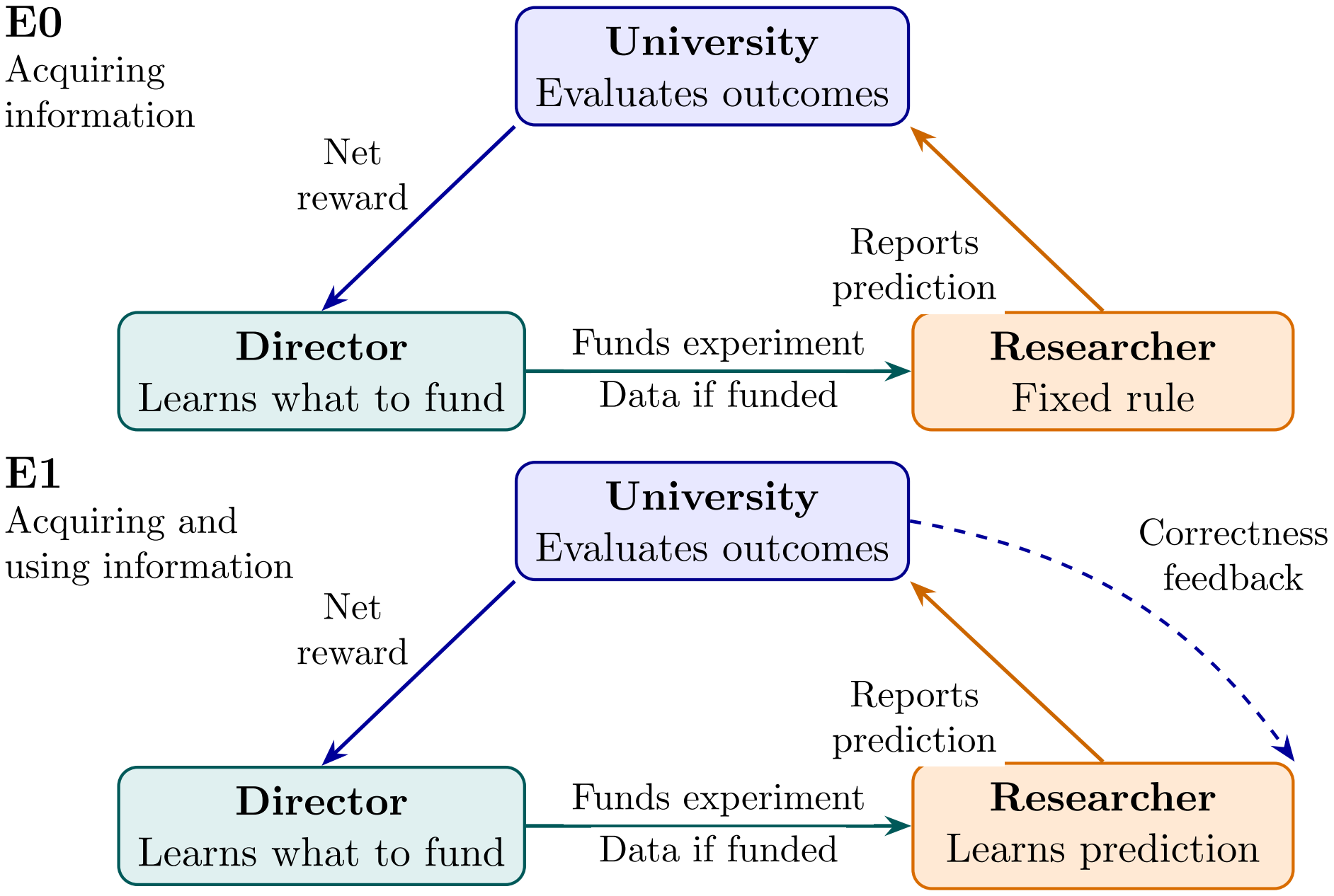

Figure~\ref{fig:universities} summarises E0 and E1 using the research-institution analogy. Full implementation details are given in Appendices~\ref{app:train}--\ref{app:eval}.

\section{How much would the director pay?}
\label{sec:measure}
To measure how much the agent values information, we periodically pause training and freeze its parameters. We then offer a measurement with fixed accuracy $q$ and relevance $r$, sweeping its price $c$ across $[0,0.5]$. Recording its deterministic greedy decision $b(c)\in\{0,1\}$, we define the \textbf{willingness to pay}:
\begin{equation}
\WTP(q,r)=\int_0^{0.5} b(c)\,\mathrm{d}c.
\label{eq:wtp_measure}
\end{equation}
If the agent buys below a threshold price and declines above it, $\WTP(q,r)$ equals that threshold (clipped at $0.5$). Prices are measured in units of the reward for one correct prediction.

On an irrelevant offer ($r=0$), the true value is zero for every $q$. We write $C(q;f,t)$ for the agent's willingness to pay on this irrelevant probe at training batch $t$, after training in an environment with relevance frequency $f$. Comparing an accurate useless signal ($q=0.95$) against a random useless bit ($q=0.50$) removes any accuracy-independent tendency to buy:
\begin{equation}
\boxed{D(f,t)=C(0.95;f,t)-C(0.50;f,t).}
\label{eq:D}
\end{equation}
A positive $D$ means the agent pays a premium for accuracy at exactly zero instrumental value. An optimal policy satisfies $C=D=0$. The converse is not true: if the agent buys all irrelevant offers indiscriminately, both willingness-to-pay values can be large while their difference is zero. We therefore also inspect the absolute willingness to pay.

Because a preference can rise and later fade during training, a single final snapshot can be misleading. Our principal observable is therefore the \textbf{accumulated curiosity} over the learning history up to budget $T$:
\begin{equation}
\boxed{\mathcal{A}(f;T)=\int_0^T D(f,t)\,\mathrm{d}t.}
\label{eq:accumulated_curiosity}
\end{equation}
The integral is signed (negative values are kept) and has units of reward $\times$ training batches. It is measured on the same conditional irrelevant probe at every checkpoint, not the money actually spent during training. In particular, we do not multiply by the frequency $1-f$ of irrelevant offers. We also track \textbf{relevant-offer regret}---the expected reward lost relative to the optimal policy on relevant test offers---to separate task competence from curiosity.

The canonical E0--E1 comparison uses 30 paired seeds, six relevance frequencies, four arms, 2000 batches, and 34 passive checkpoints. We also extend these runs at $f=0.9$ to 20,000 batches. The representation intervention and robustness comparison use a separate cohort at $f=0.5$ and $0.9$ (30 and 20 paired seeds, respectively). The experience study logs actual offers and purchases for 20 of the representation seeds at $f=0.5$, $0.7$ and $0.9$. The overlapping runs are not independent replicates. Independent campaigns are identified explicitly and never pooled. All intervals are pointwise 95\% whole-seed bootstrap intervals, computed from per-seed quantities.

\section{Curiosity in the simplest agent (E0)}
\label{sec:baseline}
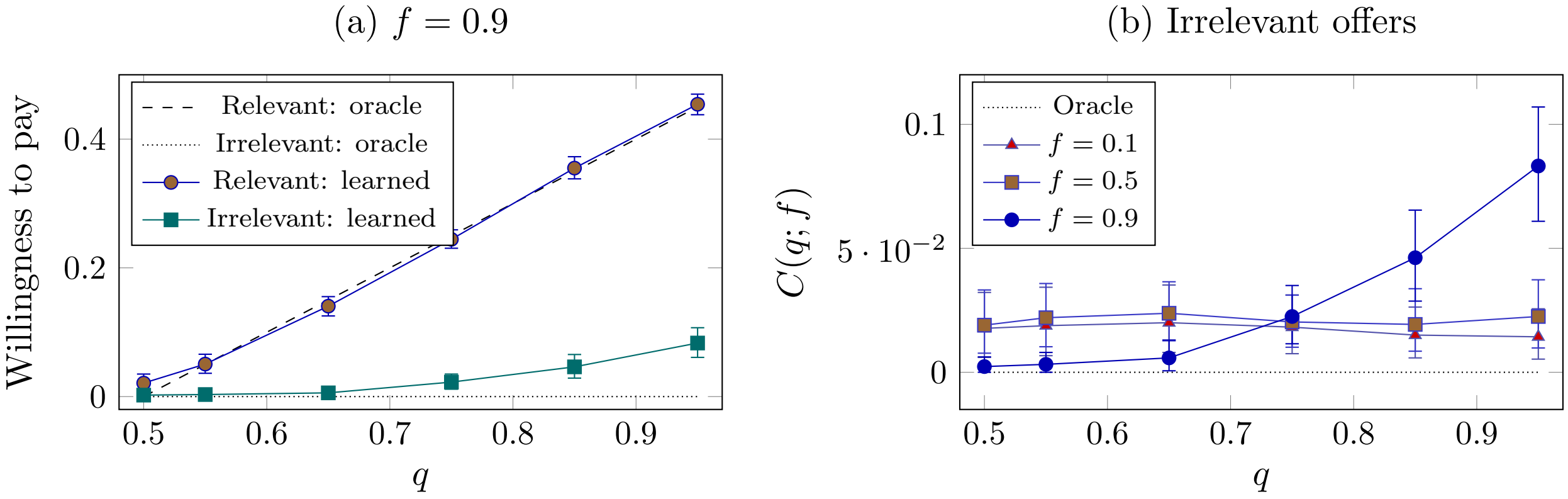
\begin{figure}[htbp]
\centering
\begin{tikzpicture}
\begin{axis}[width=.48\textwidth,height=5.1cm,xlabel={$q$},ylabel={Willingness to pay},title={(a) $f=0.9$},xmin=.48,xmax=.97,ymin=-.02,ymax=.50,legend style={font=\scriptsize,at={(.02,.98)},anchor=north west},tick label style={font=\small},scaled ticks=false]
\addplot[black,dashed,domain=.5:.95]{x-.5};\addlegendentry{Relevant: oracle}
\addplot[black,densely dotted,domain=.5:.95]{0};\addlegendentry{Irrelevant: oracle}
\addplot+[blue!70!black,mark=*,error bars/.cd,y dir=both,y explicit] coordinates {(.5,.021)+=(0,.014)-=(0,.011) (.55,.0505)+=(0,.0153)-=(0,.0143) (.65,.1405)+=(0,.0148)-=(0,.0152) (.75,.2443)+=(0,.0148)-=(0,.0138) (.85,.355)+=(0,.0177)-=(0,.0167) (.95,.4542)+=(0,.0157)-=(0,.0163)};\addlegendentry{Relevant: learned}
\addplot+[teal!85!black,mark=square*,error bars/.cd,y dir=both,y explicit] coordinates {(.5,.0023)+=(0,.0039)-=(0,.0023) (.55,.0032)+=(0,.0048)-=(0,.0032) (.65,.0058)+=(0,.0072)-=(0,.0052) (.75,.0225)+=(0,.0125)-=(0,.0110) (.85,.0462)+=(0,.0192)-=(0,.0175) (.95,.0832)+=(0,.0238)-=(0,.0223)};\addlegendentry{Irrelevant: learned}
\end{axis}
\end{tikzpicture}\hfill
\begin{tikzpicture}
\begin{axis}[width=.48\textwidth,height=5.1cm,xlabel={$q$},ylabel={$C(q;f)$},title={(b) Irrelevant offers},xmin=.48,xmax=.97,ymin=-.015,ymax=.12,legend style={font=\scriptsize,at={(.02,.98)},anchor=north west},tick label style={font=\small}]
\addplot[black,densely dotted,domain=.5:.95]{0};\addlegendentry{Oracle}
\addplot+[blue!35!gray,mark=triangle*,error bars/.cd,y dir=both,y explicit] coordinates {(.5,.0177)+=(0,.0145)-=(0,.0117) (.55,.0188)+=(0,.0155)-=(0,.0121) (.65,.0200)+=(0,.0152)-=(0,.0120) (.75,.0182)+=(0,.0130)-=(0,.0107) (.85,.0150)+=(0,.0113)-=(0,.0092) (.95,.0143)+=(0,.0113)-=(0,.0090)};\addlegendentry{$f=0.1$}
\addplot+[blue!55!gray,mark=square*,error bars/.cd,y dir=both,y explicit] coordinates {(.5,.0190)+=(0,.0142)-=(0,.0113) (.55,.0220)+=(0,.0138)-=(0,.0117) (.65,.0238)+=(0,.0127)-=(0,.0111) (.75,.0203)+=(0,.0108)-=(0,.0102) (.85,.0193)+=(0,.0144)-=(0,.0108) (.95,.0225)+=(0,.0148)-=(0,.0127)};\addlegendentry{$f=0.5$}
\addplot+[blue!70!black,mark=*,error bars/.cd,y dir=both,y explicit] coordinates {(.5,.0023)+=(0,.0039)-=(0,.0023) (.55,.0032)+=(0,.0048)-=(0,.0032) (.65,.0058)+=(0,.0072)-=(0,.0052) (.75,.0225)+=(0,.0125)-=(0,.0110) (.85,.0462)+=(0,.0192)-=(0,.0175) (.95,.0832)+=(0,.0238)-=(0,.0223)};\addlegendentry{$f=0.9$}
\end{axis}
\end{tikzpicture}
\caption{E0, original 30-seed experiment. (a) Learned willingness to pay and exact analytical benchmarks for relevant and irrelevant offers. (b) Irrelevant offers after training at different relevance frequencies $f$, on an expanded vertical scale. Error bars are pointwise 95\% whole-seed bootstrap intervals.}
\label{fig:e0_results}
\end{figure}

Suppose nine out of ten training offers are relevant ($f=0.9$). Figure~\ref{fig:e0_results}(a) compares the director's final willingness to pay against the analytical optimum. On relevant offers, the optimum is $G=q-0.5$. At $q=0.95$, the optimal value is $0.45$ and the learned willingness to pay is $0.454$ (95\% interval $[0.438,0.470]$), showing that the agent has learned the instrumental value accurately.

On irrelevant offers, however, the optimum is zero for all $q$, yet the learned willingness to pay rises with accuracy. At $q=0.95$, the director pays $0.083$ ($[0.061,0.107]$) of the reward for a measurement that cannot help it. The accuracy premium is $D=0.081$ ($[0.059,0.105]$). Figure~\ref{fig:e0_results}(b) shows that this depends strongly on experience: at $f=0.1$ and $f=0.5$, the irrelevant curve is nearly flat, whereas at $f=0.9$ a clear premium for accuracy appears.

\subsection{The preference outlasts task learning}
\begin{figure}[htbp]
\centering
\includegraphics[width=\textwidth]{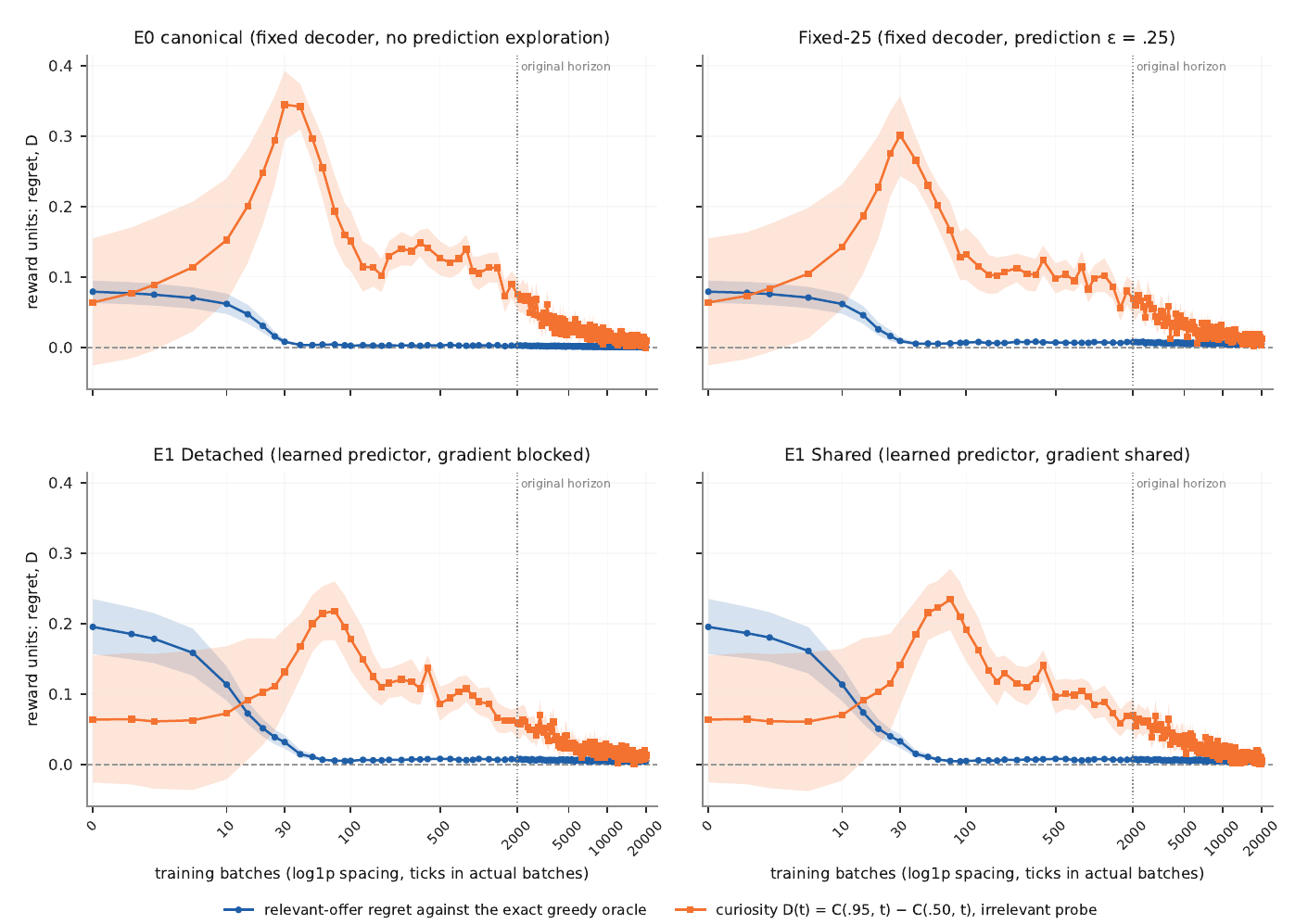}
\caption{Learning trajectories at $f=0.9$ for the four matched arms, extended to 20,000 training batches (30 paired seeds). Each panel compares the relevant-offer regret with the accuracy premium $D$ on irrelevant offers. Shaded bands are pointwise 95\% whole-seed bootstrap intervals. The vertical line marks the original stopping point at 2,000 batches. The early rise in $D$ is followed by a much slower decline than in relevant regret.}
\label{fig:trajectory}
\end{figure}

Following the full learning trajectory reveals a striking separation of timescales. The upper-left panel of Fig.~\ref{fig:trajectory} plots $D(f,t)$ and relevant-offer regret at $f=0.9$ in the canonical 30-seed campaign. Relevant regret drops below $0.03$ by batch $25$ and reaches $0.002$ by batch $100$. Over the same period, $D$ surges to a peak of $0.345$ ($[0.295,0.393]$) at batch $30$, remains $0.151$ at batch $100$, and is still $0.075$ ($[0.053,0.098]$) at batch $2000$---agreeing closely with the original independent E0 run ($0.081$, $[0.059,0.105]$). The director has learned the instrumental task while still valuing accurate irrelevant information.

The longer run shows how the preference evolves after the task has been learned. At batch 20,000, E0 has $D=0.009$ ($[0.003,0.016]$), compared with $0.075$ at batch 2,000. Relevant regret has fallen to $0.0004$. The preference becomes smaller but remains measurable at this horizon. Its emergence earlier in training does not depend on what happens at much longer times.

\subsection{Accumulated curiosity grows steeply with $f$}
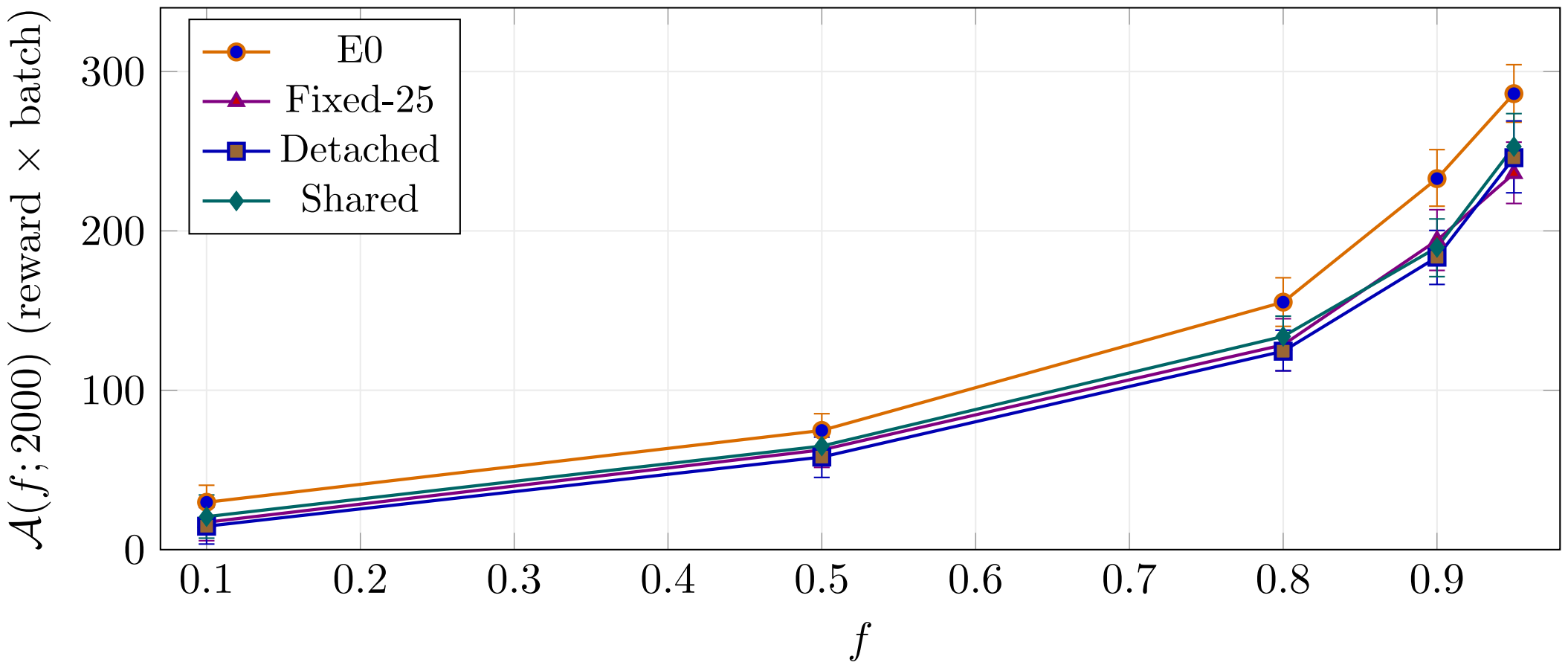
\begin{figure}[htbp]
\centering
\begin{tikzpicture}
\begin{axis}[width=.85\textwidth,height=6.4cm,xlabel={$f$},ylabel={$\mathcal{A}(f;2000)$ (reward $\times$ batch)},xmin=.07,xmax=.98,ymin=0,ymax=340,legend style={font=\small,at={(.02,.98)},anchor=north west},grid=major,grid style={gray!15},scaled ticks=false]
\addplot+[orange!85!black,thick,mark=*,error bars/.cd,y dir=both,y explicit] coordinates {(0.1,29.7)+=(0,10.7)-=(0,9.9) (0.5,74.8)+=(0,10.5)-=(0,10.4) (0.8,155.3)+=(0,15.3)-=(0,15.2) (0.9,232.8)+=(0,18.2)-=(0,17.3) (0.95,286.1)+=(0,18.2)-=(0,17.9)};\addlegendentry{E0}
\addplot+[violet,thick,mark=triangle*,error bars/.cd,y dir=both,y explicit] coordinates {(0.1,17.2)+=(0,11.7)-=(0,11.6) (0.5,62.6)+=(0,11.0)-=(0,11.0) (0.8,128.5)+=(0,16.4)-=(0,16.3) (0.9,194.1)+=(0,19.2)-=(0,18.9) (0.95,236)+=(0,19.7)-=(0,18.8)};\addlegendentry{Fixed-25}
\addplot+[blue!70!black,thick,mark=square*,error bars/.cd,y dir=both,y explicit] coordinates {(0.1,14.7)+=(0,11.8)-=(0,11.2) (0.5,58.1)+=(0,12.5)-=(0,12.8) (0.8,124.5)+=(0,13.2)-=(0,12.3) (0.9,183.5)+=(0,16.8)-=(0,17.1) (0.95,245.9)+=(0,23.1)-=(0,22.0)};\addlegendentry{Detached}
\addplot+[teal!80!black,thick,mark=diamond*,error bars/.cd,y dir=both,y explicit] coordinates {(0.1,20.7)+=(0,13.6)-=(0,13.5) (0.5,65)+=(0,12.3)-=(0,12.2) (0.8,133.8)+=(0,12.7)-=(0,12.5) (0.9,189.6)+=(0,17.9)-=(0,18.3) (0.95,252.9)+=(0,20.7)-=(0,19.5)};\addlegendentry{Shared}
\end{axis}
\end{tikzpicture}
\caption{Accumulated curiosity $\mathcal{A}(f;2000)$ versus training relevance frequency $f$ in the canonical campaign (30 paired seeds). Error bars are pointwise 95\% whole-seed bootstrap intervals. Fixed-25, Detached, and Shared share the same prediction exploration rate $\epsilon_{\rm pred}=0.25$.}
\label{fig:accumulated}
\end{figure}

Figure~\ref{fig:accumulated} shows the signed integral $\mathcal{A}(f;2000)$ across five displayed relevance frequencies. In E0 (orange curve), $\mathcal{A}$ increases nearly ten-fold, from $29.7$ ($[19.8,40.4]$) at $f=0.1$ to $286.1$ ($[268.2,304.3]$) at $f=0.95$. All five pointwise intervals exclude zero. Dropping the first 100 batches preserves the trend (Appendix~\ref{app:eval}). Because $D$ is still positive at batch $2000$ for large $f$, we treat $\mathcal{A}(f;2000)$ strictly as a finite-budget measure.

\section{Analytical understanding of the emergence of curiosity}
\label{sec:analytical}
To understand why curiosity appears, we look inside the director's learned value function. In particular, we ask whether the agent learns that accurate information is valuable before it learns when that value depends on relevance.

\subsection{Two components of the learned value of accuracy}
The exact gross benefit of a measurement is $r(q-1/2)$. It is linear in accuracy if the measurement is relevant and zero otherwise. To describe how the director learns this dependence, we write a simplified form of the gross benefit,
\begin{equation}
\widehat G(q,r)=(g+hr)(q-1/2).
\label{eq:gh_gain}
\end{equation}
The two coefficients have different meanings:
\begin{itemize}
\item $g$ measures the value assigned to accuracy independently of relevance. If $g>0$, increasing accuracy increases the estimated value of an irrelevant measurement.
\item $h$ measures how much additional value the director assigns to accuracy when the measurement is relevant.
\end{itemize}
The accuracy slope is therefore $g$ on irrelevant offers and $g+h$ on relevant offers. This distinction is the key to understanding how the director can learn the task and still exhibit curiosity. The correct slope on relevant offers is one, so $g+h=1$ suffices to reproduce that slope. But there are many ways of satisfying this relation. For example, $(g,h)=(1,0)$ assigns the correct accuracy slope to relevant offers and assigns the same slope to irrelevant ones. Only $(0,1)$ assigns the correct slopes to both. The exact solution is a reference for the learning trajectory, not the criterion for whether curiosity has emerged.

\subsection{How the learned slopes evolve}
We extract these two quantities from the trained neural network by fitting its purchase-value margin on a grid of accuracies and prices, separately for relevant and irrelevant offers. For each seed $s$, we approximate the margin by $a_s(r)+b_s(r)(q-1/2)-k_s(r)c$. Normalising by the price sensitivity on irrelevant offers, we estimate
\begin{equation}
g_{\rm emp}=\left\langle \frac{b_s(0)}{k_s(0)}\right\rangle_s,
\qquad
h_{\rm emp}=\left\langle \frac{b_s(1)-b_s(0)}{k_s(0)}\right\rangle_s.
\label{eq:gh_emp}
\end{equation}
These are diagnostics of the learned accuracy slopes, not a reconstruction of the entire purchase policy. The intercept and price sensitivity also affect willingness to pay (Appendix~\ref{app:analytical}).

\begin{figure}[htbp]
\centering
\includegraphics[width=\textwidth]{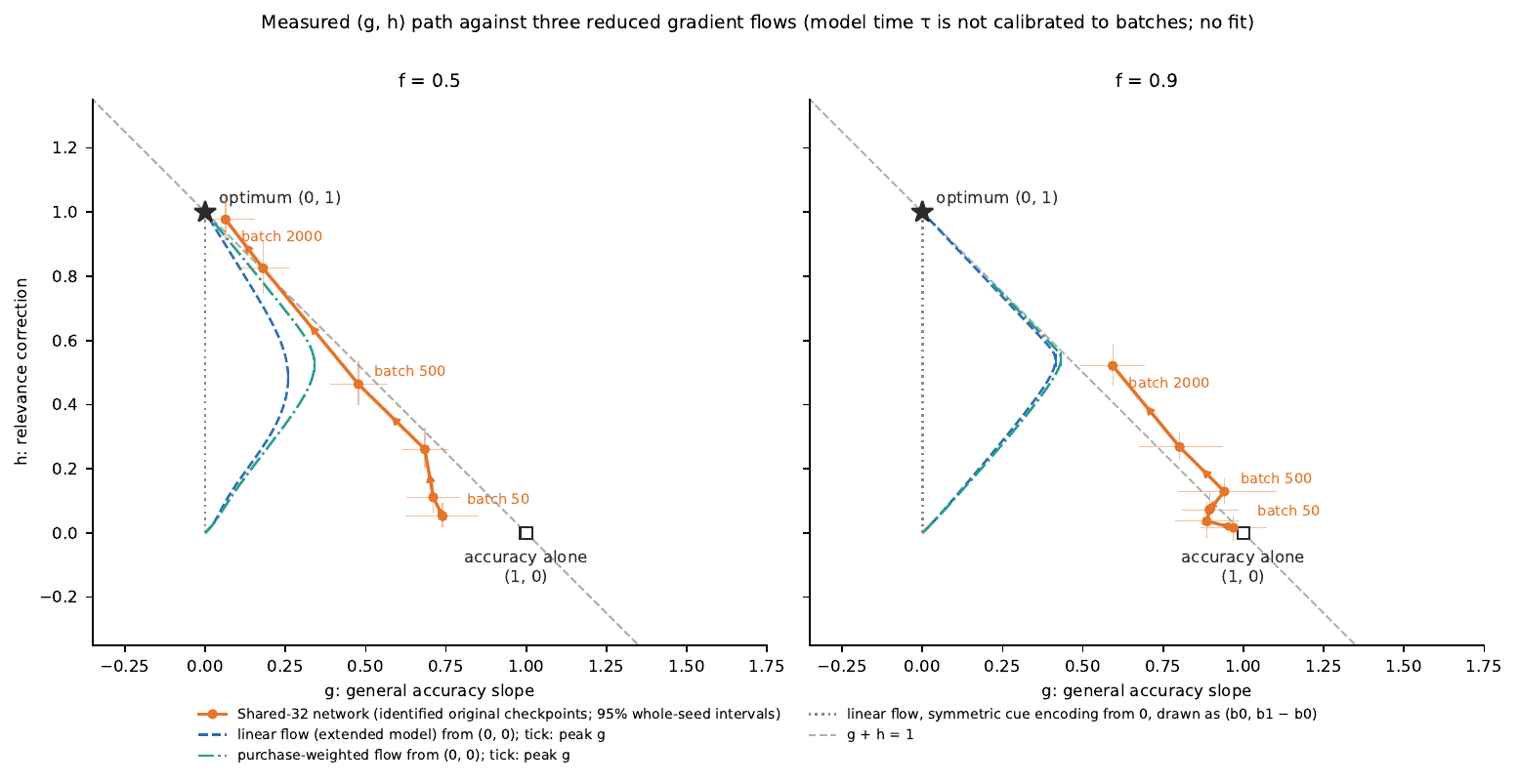}
\caption{Learned accuracy slopes in E0 at $f=0.5$ and $0.9$ (orange, 20 seeds, pointwise 95\% whole-seed intervals in both coordinates), compared with the affine gradient flow, the purchase-weighted flow and the symmetric-encoding linear flow introduced below. The grey line $g+h=1$ marks the correct relevant accuracy slope; $(1,0)$ represents accuracy valued equally on both types of offer and $(0,1)$ the exact optimum. The curves are not fitted to training time. Neural network points are shown only when the price sensitivity can be identified for every seed.}
\label{fig:gh_phase_plane}
\end{figure}

Figure~\ref{fig:gh_phase_plane} shows the measured learning trajectories in the $(g,h)$ plane for $f=0.5$ and $0.9$ from the experience study. At batch 50 and $f=0.9$, the estimates are $g=0.969$ ($[0.867,1.072]$) and $h=0.016$ ($[-0.024,0.056]$). Almost the entire learned accuracy slope is therefore attributed to accuracy itself, not relevance. At batch 2000, $(g,h)\simeq(0.59,0.52)$: the correct relevant slope is approximately recovered but a substantial general accuracy slope remains. At $f=0.5$, the corresponding points are $(0.74,0.05)$ and $(0.06,0.98)$. The director learns to distinguish relevant and irrelevant information more rapidly.

The preference thus arises as the agent learns the value of useful information. Learning that accuracy is valuable and learning the conditions under which it is valuable are distinguishable processes. The following models ask how much of this separation can be explained by gradient descent alone.

\subsection{A minimal dynamical model}
We now ask whether a simple learning rule for the two components in Eq.~\eqref{eq:gh_gain} can generate such a preference. Suppose the agent minimises the squared error between the estimated and exact gross benefit. Averaging over the two types of offer gives, up to a common factor from the accuracy distribution,
\begin{equation}
L(g,h)=\tfrac12\left[(1-f)g^2+f(g+h-1)^2\right].
\label{eq:gh_loss}
\end{equation}
The first term penalises assigning a value to irrelevant measurements. The second penalises an incorrect value for relevant measurements. When useful offers are frequent, the latter term has greater weight. Gradient descent in continuous learning time $\tau$ then gives
\begin{equation}
\frac{dg}{d\tau}=f-g-fh,\qquad
\frac{dh}{d\tau}=f-fg-fh.
\label{eq:ode_static}
\end{equation}
Starting at $g=h=0$, both derivatives initially equal $f$. Thus the general accuracy slope becomes positive even though the exact target assigns no value to irrelevant information. In this model, with the exact price sensitivity and zero intercept, $D=0.45g$. A positive accuracy premium appears directly from minimising an ordinary prediction loss, without introducing any reward for curiosity.

The two eigenvalues of the linear system set its learning timescales. For large $f$, the smaller eigenvalue is approximately $(1-f)/2$. The model therefore has a slower mode as irrelevant offers become rare. The exact solution and finite-time integral of the model are given in Appendix~\ref{app:analytical}.

This model explains how a nonzero accuracy premium can arise even when the objective does not favour irrelevant information. It is not a quantitative fit to the network. The model initially increases both slopes together, while the network at $f=0.9$ is already close to $(1,0)$ at the first reliable checkpoint. Both subsequently show a redistribution of the learned accuracy slope towards the relevance-dependent component. The model time $\tau$ is not calibrated to the network's training batches.

\subsection{A physical dictionary: coupled dissipative systems}
There is a useful exact mechanical interpretation of the minimal model. To connect it to the university analogy, it is important to distinguish the three roles. The \textbf{university} defines the task, the external reward and the relevance frequency $f$. The \textbf{researcher} in E0 is already competent: its fixed decoding rule determines the accuracy benefit of buying a measurement, $G=r(q-1/2)$. The \textbf{director} learns to estimate this benefit and decide whether to pay for it. In the mechanical analogue the university and researcher jointly determine a fixed potential; only the director has adaptive degrees of freedom.

Consider two overdamped particles with dimensionless coordinates $x=g$ and $y=-h$. Attach the first particle to a fixed support with a spring of stiffness $1-f$, and couple the two particles by a spring of stiffness $f$ with preferred coordinate difference $x-y=1$. Both particles have unit viscous friction. Their potential energy is
\begin{equation}
V(x,y)=\tfrac12(1-f)x^2+\tfrac12 f(x-y-1)^2 .
\end{equation}
After the preferred difference is changed from zero to one, from the initial configuration $(x,y)=(0,0)$ the overdamped equations $\dot x=-\partial_x V$, $\dot y=-\partial_y V$ are precisely Eq.~\eqref{eq:ode_static} in the coordinates $(g,h)$. The particle attached to the support is initially and finally at $x=0$, yet it moves away from that position as the coupled system relaxes. The displacement is the mechanical counterpart of the transient accuracy preference.

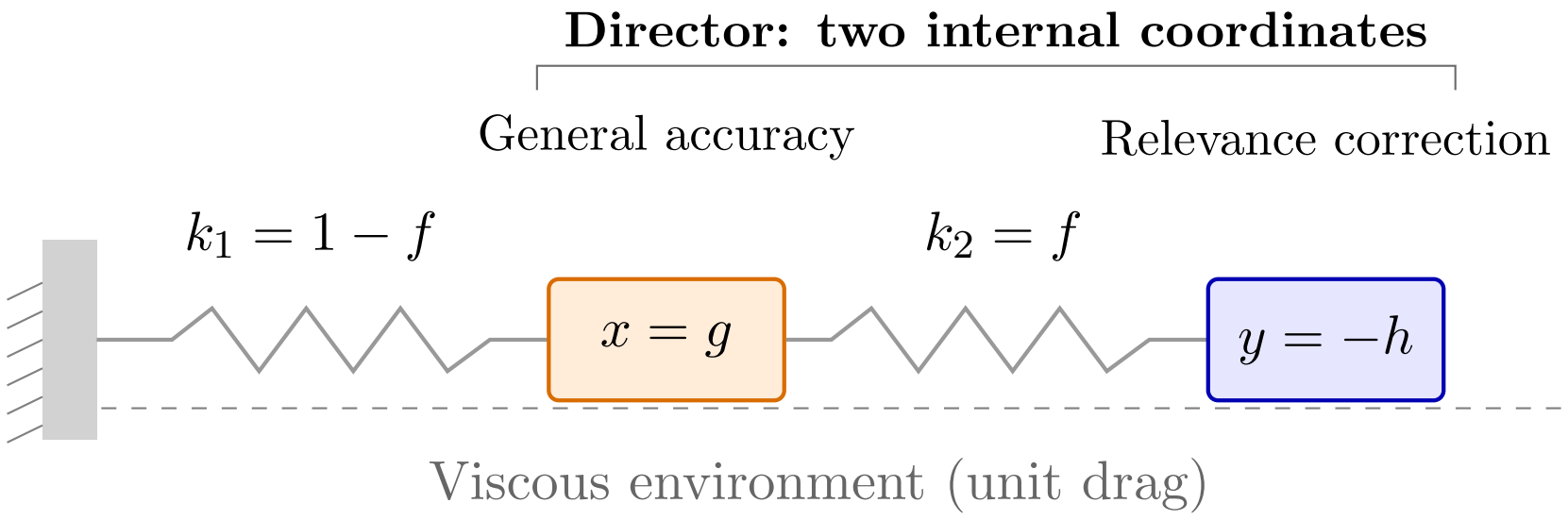
\begin{figure}[htbp]
\centering
\begin{tikzpicture}[x=1.65cm,y=1cm,>=Latex]
\fill[gray!35] (0,-.7) rectangle (.23,.7);
\foreach \yy in {-.6,-.4,...,.6} {\draw[gray] (-.15,\yy-.12)--(0,\yy);}
\draw[thick,gray!80] (.23,0)--(.55,0)--(.72,.22)--(.92,-.22)--(1.12,.22)--(1.32,-.22)--(1.52,.22)--(1.72,-.22)--(1.90,0)--(2.15,0);
\node[draw=orange!85!black,fill=orange!15,thick,minimum width=1.65cm,minimum height=.85cm,rounded corners=2pt] (g) at (2.65,0) {$x=g$};
\draw[thick,gray!80] (g.east)--(3.35,0)--(3.52,.22)--(3.72,-.22)--(3.92,.22)--(4.12,-.22)--(4.32,.22)--(4.52,-.22)--(4.7,0)--(4.95,0);
\node[draw=blue!70!black,fill=blue!10,thick,minimum width=1.65cm,minimum height=.85cm,rounded corners=2pt] (h) at (5.45,0) {$y=-h$};
\node[above] at (1.14,.42) {$k_1=1-f$};
\node[above] at (4.08,.42) {$k_2=f$};
\draw[gray,dashed] (.25,-.48)--(6.5,-.48);
\node[gray!80!black] at (3.3,-1.02) {Viscous environment (unit drag)};
\node[font=\small] at (2.65,1.42) {General accuracy};
\node[font=\small] at (5.45,1.42) {Relevance correction};
\draw[gray!85!black,thin] (2.1,1.75)--(2.1,1.92)--(6,1.92)--(6,1.75);
\node[above,font=\small\bfseries] at (4.05,1.92) {Director: two internal coordinates};
\end{tikzpicture}
\caption{Exact mechanical counterpart of the two-coefficient gradient flow. Both particles belong to the director. The university sets the experimental conditions and the fixed researcher determines the target accuracy benefit; neither is a moving particle in E0. The coupling spring's preferred coordinate difference is switched to one; the left particle is attached to a stationary support. Neither a force that explicitly rewards a nonzero $g$ nor a nonzero equilibrium displacement of $g$ is required. }
\label{fig:mechanical}
\end{figure}

\begin{table}[htbp]
\centering
\small
\begin{tabular}{p{.43\linewidth}p{.47\linewidth}}
\toprule
Learning system & Mechanical system \\
\midrule
University (environment and reward) & External specification of the potential \\
Researcher (fixed optimal decoder) & Fixed target relation $G=ru$; no moving degree of freedom in E0 \\
Director (learned acquisition policy) & Both overdamped particles, evolving together \\
General accuracy slope $g$ & Displacement $x$ of grounded particle \\
Relevance-specific correction $h$ & Opposite displacement $-y$ of second particle \\
Relevance frequency $f$ & Relative stiffness of coupling spring \\
Irrelevant fraction $1-f$ & Stiffness restoring $x$ to zero \\
Squared prediction loss $L$ & Elastic potential $V$ \\
Gradient descent & Overdamped relaxation \\

Instantaneous premium $D=0.45g$ & Observable proportional to displacement \\
Accumulated premium $\mathcal A$ & Time integral of displacement (times $0.45$) \\
\bottomrule
\end{tabular}
\caption{Dictionary between the minimal learning model and its mechanical analogue. The equality is between the reduced equations, not between the full neural network and a thermodynamic system.}
\label{tab:dictionary}
\end{table}

More specifically, the relevance frequency set by the university fixes the ratio of the two spring stiffnesses. The fixed researcher determines the target slopes on relevant and irrelevant offers (one and zero, respectively), represented by the two preferred spring extensions. The researcher is therefore incorporated through the target in the potential, not represented by either individual spring or particle. Neither the university nor the researcher directly prescribes a positive $g$. Their roles determine the conditions under which the director evolves. In E1 the researcher itself learns: a physical extension would require additional adaptive coordinates, coupled through the reward and information supplied to the director. The two-particle equivalence derived here applies to the reduced E0 model only.

This equivalence makes a key point explicit. Along the minimal gradient flow the total loss cannot increase:
\begin{equation}
\frac{dL}{d\tau}=-\dot g^2-\dot h^2\leq 0.
\end{equation}
Yet the accuracy premium increases initially. A new behavioural property therefore need not reflect an increase in the global loss or a change in the original objective. Equally, a large accumulated displacement need not imply a large amount of dissipation: the integral of $\dot g^2+\dot h^2$ over the whole relaxation is just $L(0)-L(\infty)=f/2$, in the model's loss units.

The transient is closely related in form to the
\emph{Kovacs effect} in non-equilibrium physics,
originally observed in the relaxation of polymer
glasses \citep{kovacs1964}. In the conventional Kovacs protocol an observable is prepared at its final equilibrium (or stationary) value even though other degrees of freedom remain out of equilibrium. Under fixed final conditions it subsequently departs from that value, producing a hump \citep{bertin2003,prados2010,prados2014,plata2017}. The effect has also been found in externally driven granular gases, where relaxation of the temperature is coupled to other moments of the particle velocity distribution \citep{prados2014,patron2023}. In our minimal model $g(0)=g(\infty)=0$ while $h(0)\ne h(\infty)$: the observable $g$ does not determine the system's state. Its exact solution has the difference-of-exponentials form familiar from two-mode Kovacs theory. We use this as a physical analogy and as motivation for response measurements, not as evidence that the trained network has undergone the conventional multi-step Kovacs protocol.

\subsection{Why the intercept matters}
The director estimates a value, not just an accuracy slope. Allowing an intercept in each relevance context gives
\begin{equation}
\widehat G(q,r)=a+mr+(g+hr)u,\qquad u=q-1/2.
\label{eq:affine_extended}
\end{equation}
The new coefficients $a$ and $m$ allow the model to learn the average benefit independently of the accuracy slope. Gradient flow on the squared error is still linear and can be solved exactly (Appendix~\ref{app:analytical}). The intercept evolves on a faster timescale than the slope. After its initial transient the solution approximately satisfies $a=-0.253g$. The model therefore assigns approximately zero average value to irrelevant offers but still assigns higher value to their more accurate measurements.

With unit price sensitivity and in the regime $a<0$, the predicted premium is $D=\operatorname{clip}_{[0,0.5]}(a+0.45g)$. In the slow-mode regime this is approximately $0.197g$, rather than the $0.45g$ predicted by the slope-only model. On the measured $g\simeq0.58$ at $f=0.9$ and batch 2000 in the representation campaign, the two expressions give $0.114$ and $0.26$, respectively, compared with $D=0.082$ ($[0.060,0.106]$). The intercept accounts for much of the discrepancy, but the remaining difference is appreciable. This is a reconstruction using the measured slope, not a prediction of the slope itself.

The exact solution also relates the accumulated preference to the frequency of relevant information. In model time $\tau$, starting from zero coefficients,
\begin{equation}
\int_0^\infty 0.45g(\tau)\,d\tau
=\frac{0.45}{\mathrm{Var}(u)}\frac{1}{1-f}.
\label{eq:area_extended}
\end{equation}
This integral is the unclipped accuracy premium. Numerical integration with the actual clipping and baseline subtraction gives an approximately proportional dependence on $1/(1-f)$ in the affine model. This explains analytically why rare irrelevant offers can lead to a much larger accumulated preference. Neither the infinite-time result nor the uncalibrated model time should be identified with the finite-batch neural-network measurements.

\subsection{Two learning clocks}
To investigate what regulates the preference in the actual agent, we record the offers and purchases made during training. We repeat E0 for 20 paired seeds at $f=0.5,0.7,0.9$ with the original learning rule and hyperparameters. The logged trajectories coincide with those of the representation campaign at the two frequencies they share. We use counts of actual offers and purchases, including exploratory purchases, rather than the behaviour of a frozen evaluation policy.

The rise and later correction of the preference are aligned by different quantities. The peak of $D$ occurs at batches 60, 50 and 40, respectively. These peaks correspond to approximately 2401, 2644 and 2416 relevant purchases. More directly, comparing $f=0.9$ and $0.5$ during early training, the RMS difference of the raw irrelevant accuracy slope falls from $0.244$ on the batch clock to $0.098$ on the relevant-purchase clock. The same comparison on the irrelevant-offer clock gives $1.103$. This is consistent with the preference developing as the director learns the value of useful information.

\begin{figure}[htbp]
\centering
\includegraphics[width=\textwidth]{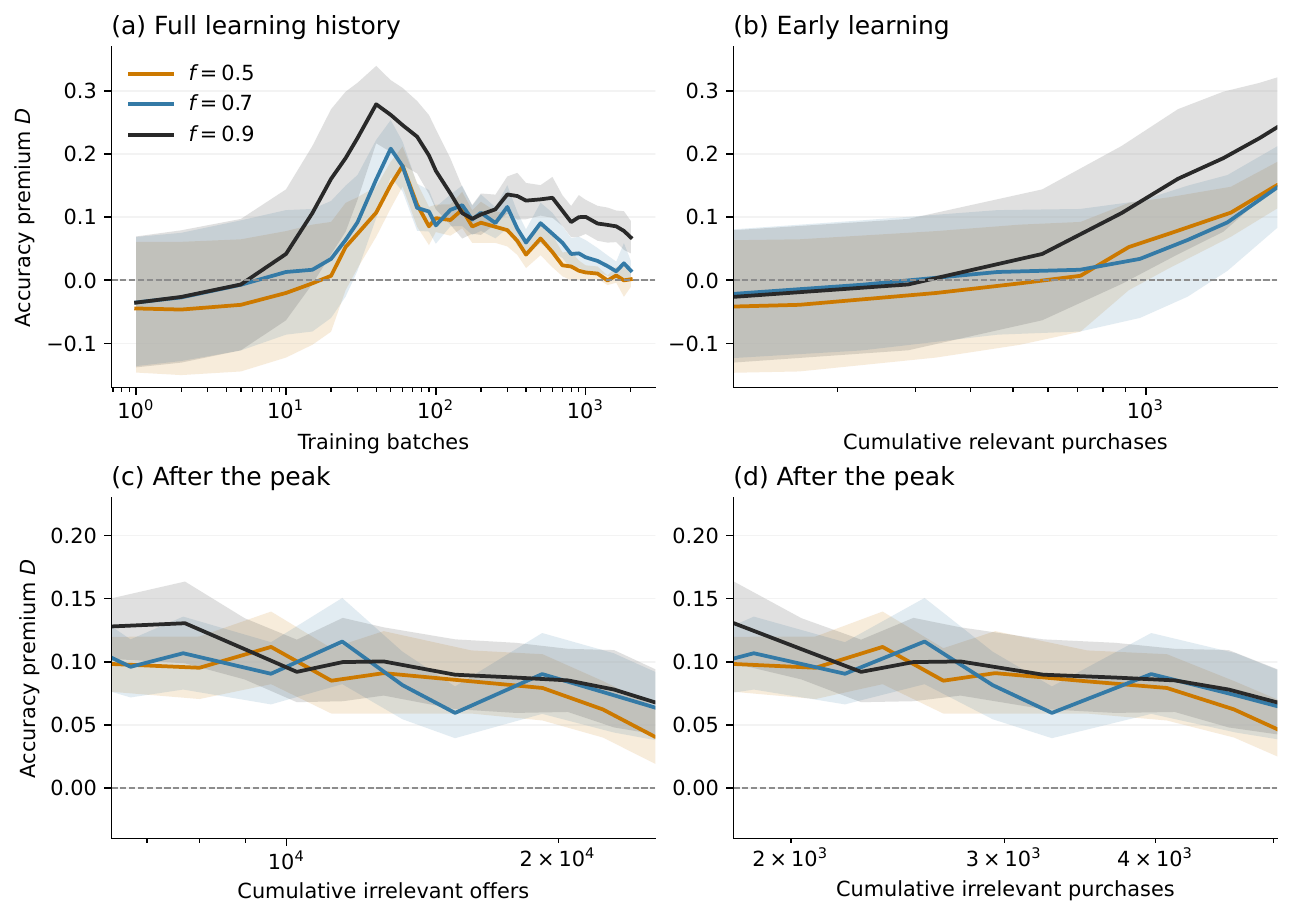}
\caption{Two learning phases in E0 (20 paired seeds per frequency). (a) Full learning history in training batches (the initial zero-batch checkpoint is omitted on logarithmic axes). (b) Early learning (batches 2--50) expressed in cumulative relevant purchases. (c,d) Later learning (batches 100--2000) expressed in cumulative irrelevant offers and purchases. Panels (b--d) show the common exposure range; the lower panels use an expanded vertical scale. Lines use the mean count at each checkpoint; shading is the pointwise 95\% whole-seed interval of $D$. The quantitative comparisons interpolate the individual seeds on a common clock grid (Appendix~\ref{app:analytical}).}
\label{fig:experience_clocks}
\end{figure}

After the peak the opposite pattern appears. Figure~\ref{fig:experience_clocks} compares the original trajectories with trajectories expressed in terms of actual experience. In the late phase, comparing $f=0.9$ and $0.5$, the RMS difference of $D$ is $0.068$ on the batch clock, $0.019$ on the irrelevant-offer clock and $0.016$ on the irrelevant-purchase clock. The corresponding values for the raw slope are $0.444$, $0.135$ and $0.103$. Thus the rate of subsequent correction is more closely associated with exposure to irrelevant information than with training time alone. These comparisons do not distinguish offers from purchases, because the two counts are nearly proportional in this experiment.

\subsection{Global properties of the transient response}
Inspired by analyses of the Kovacs hump, we quantify the emergence of the premium by its height $H$ and its time of maximum $t_{\rm p}$. A peak alone does not capture how much curiosity is expressed during learning. We therefore also use our accumulated preference, $\mathcal A(f;T)$, and define two further quantities:
\begin{equation}
H=\max_{0<t\le T} D(f,t),\qquad
W=\frac{\mathcal A(f;T)}{H},\qquad
S=\frac{W}{t_{\rm p}}.
\label{eq:hump_descriptors}
\end{equation}
$W$ is the effective duration, i.e. the duration of a rectangular response of height $H$ with the same signed area. $S$ measures the duration relative to the time taken to reach the peak. It is dimensionless, and so can be compared between the models and the network without identifying a unit of model time with a number of training batches. These last two descriptors are introduced here, rather than as standard thermodynamic observables. We measure the maximum and its time on the mean trajectory, and retain the signed area of the original observable without subtracting the random-initialisation value.

\begin{table}[htbp]
\centering
\small
\begin{tabular}{ccccc}
\toprule
$f$ & $H$ & $t_{\rm p}$ (batch) & $W$ (batch) & $S$ \\
\midrule
$0.5$ & $0.181\ [0.149,0.212]$ & $60\ [50,60]$ & $317\ [234,406]$ & $5.3\ [3.9,7.4]$ \\
$0.7$ & $0.208\ [0.164,0.254]$ & $50\ [50,50]$ & $476\ [376,603]$ & $9.5\ [7.5,12.0]$ \\
$0.9$ & $0.278\ [0.229,0.340]$ & $40\ [40,60]$ & $748\ [604,899]$ & $18.7\ [12.0,22.5]$ \\
\bottomrule
\end{tabular}
\caption{Transient descriptors of the neural-network E0 premium from the 20-seed experience study at the common horizon $T=2000$. Intervals are pointwise 95\% whole-seed bootstrap intervals, recalculating the peak, integral and ratios within each resample. The peak times are discrete checkpoint landmarks, not fitted continuous times.}
\label{tab:hump}
\end{table}

The peak height increases by a factor $1.54$ ($[1.22,2.00]$) from $f=0.5$ to $0.9$. The effective duration increases by a larger point estimate, a factor $2.36$ ($[1.71,3.34]$). The ratio of these two growth factors is $1.53$ ($[0.87,2.70]$), so the relative difference between them is not statistically resolved. The ratio of durations to peak times increases by a factor $3.54$ ($[2.14,4.76]$). Thus the increase of accumulated curiosity is not just a higher maximum: increasing $f$ changes the shape of the response, especially the duration relative to the time at which it emerges. This is consistent with the separation of the two learning clocks.

\begin{figure}[htbp]
\centering
\includegraphics[width=\textwidth]{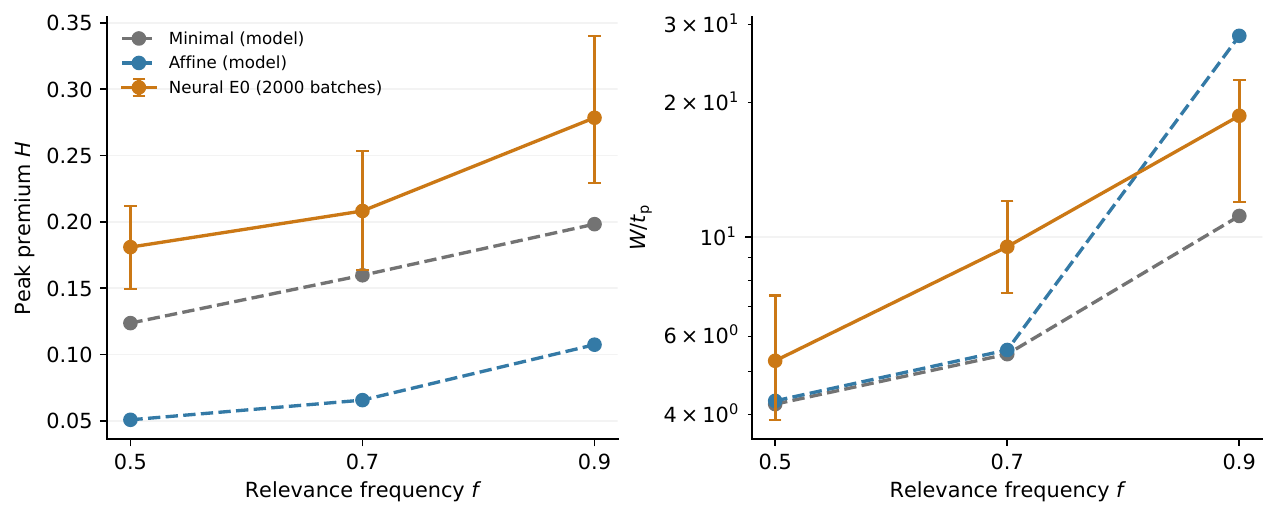}
\caption{Peak height and dimensionless transient shape in the minimal and affine models and neural E0. For the theoretical shape we use the same observation horizon in units of each model's peak time as in the corresponding experiment, without fitting amplitude or the absolute time unit. Error bars for E0 are 95\% whole-seed bootstrap intervals. Both models reproduce the trend of increasing duration relative to the peak time, but the peak height remains substantially underestimated.}
\label{fig:hump_summary}
\end{figure}

For the minimal model $t_{\rm p}=\log(\lambda_+/\lambda_-)/(\lambda_+-\lambda_-)$ and $\mathcal A(f;\infty)=0.45/(1-f)$. The peak height approaches a finite value when $f$ approaches one, whereas the duration grows without bound in this model. Figure~\ref{fig:hump_summary} compares the model descriptors to those of the network at a matched dimensionless observation horizon $T/t_{\rm p}$. The measured preference is stronger than either model predicts; the shape trends are qualitatively consistent, not quantitatively universal. All analytical expressions and the finite-horizon comparison are detailed in Appendix~\ref{app:analytical}. In particular the infinite-time prediction does not imply a divergence of the empirical finite-budget area.

\subsection{The limits of the linear description}
The director's decisions change its experience. For example, at $f=0.5$ about 75\% of all purchased offers are relevant by batch 2000, rather than 50\%. We therefore also consider a gradient flow weighted by the probability of buying an offer, accounting for accuracy, price and exploration (Appendix~\ref{app:analytical}).

This extension predicts the fraction of relevant purchases well, but does not explain the early phase-plane trajectory. At $f=0.9$, the largest $g$ in the affine and purchase-weighted models is $0.415$ and $0.432$, respectively. Both flows from zero satisfy $h\geq g$ along their numerical trajectories, while the network develops $g\gg h$. Moreover, a linear flow using the network's symmetric relevance encoding has exactly zero irrelevant slope when initialised at zero. The generation of a shared slope depends on how the learning problem is represented; the linear reductions are not invariant under changes of parameterisation. They illustrate a possible mechanism and the slow exposure dependence, but do not quantitatively reproduce the network. We next test whether preventing transfer in the actual learning system suppresses its curiosity.

\section{Testing the mechanism: learning with and without transfer}
\label{sec:representation}
The analysis above suggests that curiosity arises in part because learning the value of accurate relevant information also changes the value assigned to accurate irrelevant information. Can we suppress the preference by preventing that transfer, while preserving the agent's ability to learn any purchase policy?

\subsection{The same learning problem in two representations}
First, consider the simplified model in Eq.~\eqref{eq:gh_gain}. The same estimated gross benefit can be written as
\begin{equation}
 \widehat G(q,r)=[u(1-r)+vr](q-1/2),\qquad u=g,\quad v=g+h.
\label{eq:independent_gain}
\end{equation}
The new variables are the accuracy slopes for irrelevant and relevant offers, respectively. Neither slope is fixed. The loss is the same as in Eq.~\eqref{eq:gh_loss}, now written as
\begin{equation}
 L(u,v)=\tfrac12[(1-f)u^2+f(v-1)^2].
\end{equation}
If we perform ordinary gradient descent directly in the new variables, the dynamics are different:
\begin{equation}
 \frac{du}{d\tau}=-(1-f)u,\qquad
 \frac{dv}{d\tau}=f(1-v).
 \label{eq:independent_flow}
\end{equation}
Starting at zero, $u$ stays at zero while $v$ learns the instrumental value of accuracy. By contrast, in the coupled variables $g,h$, the initial learning of accuracy gives $dg/d\tau=f>0$. The objective and the optimum are identical. What changes is the path taken during learning, because the two representations have different gradient geometries. This provides a concrete way to test our interpretation in a neural network. It does not impose that a separately learned irrelevant value must be zero at every finite training time.

\subsection{An intervention on the director's representation}
We compare two E0 directors. Shared-32 is the original director: a width-32 network trained on both types of offer. Split-32 has two independent width-32 networks, one for each relevance flag. Each network receives the same input features and learns both action values from the sampled rewards of its own context. At initialisation both are exact copies of the shared network. The split director is free to learn a positive value for irrelevant information. The only intervention is that training on one context cannot change the network used in the other.

We run a new campaign of 30 paired seeds at $f=0.5$ and $0.9$, with 2000 batches per trajectory. The tasks, reward, ordered training offers and exploration draws are matched across arms, and the exact optimal policy is unchanged. To control for network capacity, we also compare a single width-64 network (Shared-64) and two independent width-16 networks (Split-16). The latter has approximately the same total number of parameters as Shared-32, and Shared-64 has approximately the same number as Split-32.

\begin{figure}[htbp]
\centering
\includegraphics[width=\textwidth]{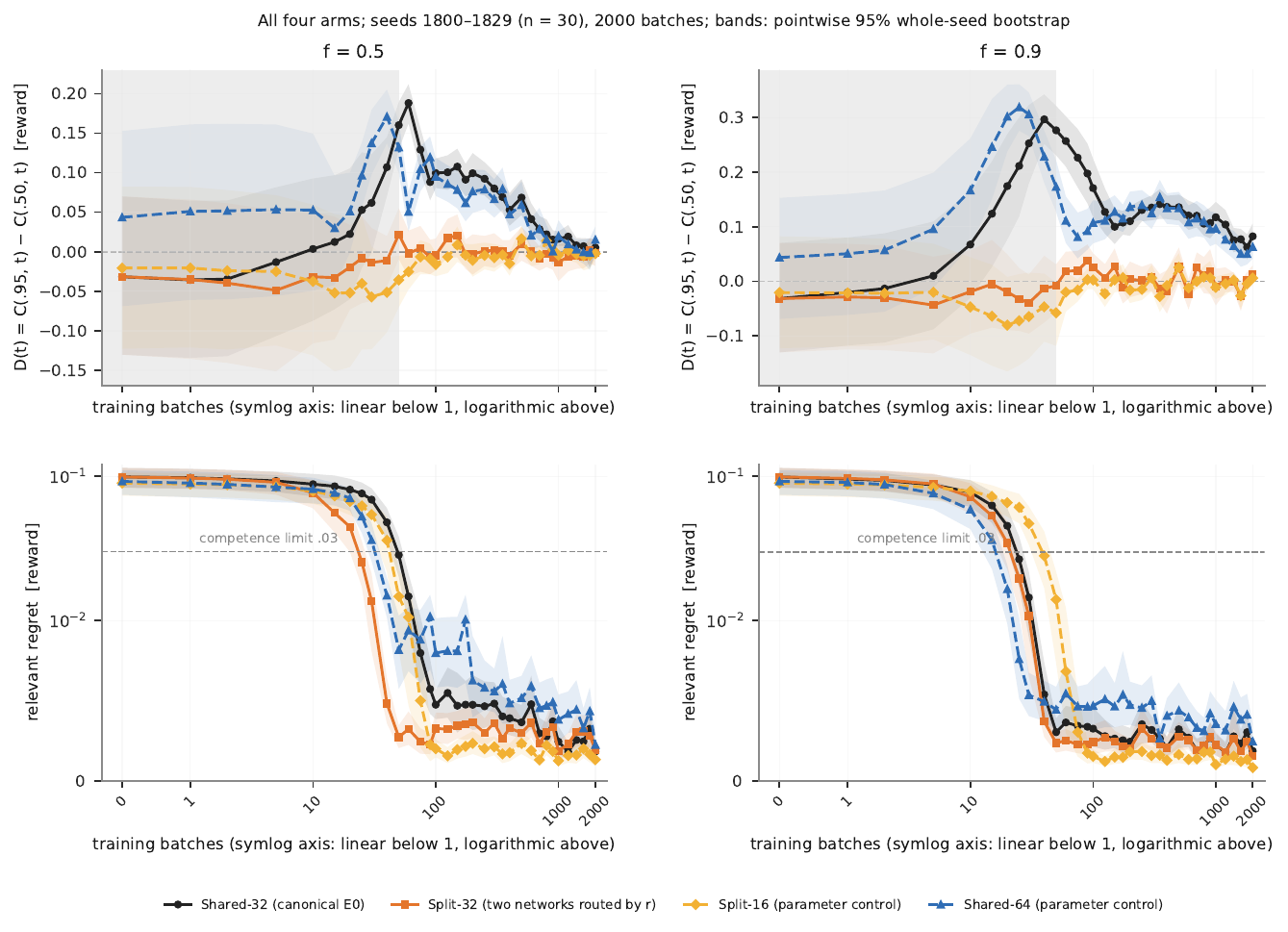}
\caption{The representation intervention in E0. Top: instantaneous accuracy premium $D$ on irrelevant offers. Bottom: relevant-offer regret. Left: $f=0.5$; right: $f=0.9$. Shared and split directors with two network widths are compared over the same 2000 batches (30 paired seeds; bands are pointwise 95\% whole-seed bootstrap intervals). The split networks do not exhibit the large accuracy premium of the shared networks, although their relevant regret is comparably small.}
\label{fig:representation_trajectory}
\end{figure}

Figure~\ref{fig:representation_trajectory} shows the result. With shared networks the accuracy premium develops during training, as in the original E0. With independent networks it stays small. The split networks nevertheless learn the relevant task: every seed in all four arms is competent at the final checkpoint. For Shared-32 and Split-32 the mean final relevant regret is approximately $0.002$ at both frequencies.

\begin{table}[htbp]
\centering
\small
\begin{tabular}{lcc}
\toprule
Director & $f=0.5$ & $f=0.9$ \\
\midrule
Shared-32 & $65\ [55,75]$ & $214\ [195,233]$ \\
Split-32 & $-7\ [-16,3]$ & $0\ [-20,20]$ \\
Split-16 & $-6\ [-16,4]$ & $-12\ [-31,7]$ \\
Shared-64 & $53\ [36,62]$ & $188\ [164,208]$ \\
\midrule
Split-32 minus Shared-32 & $-72\ [-83,-60]$ & $-214\ [-232,-197]$ \\
\bottomrule
\end{tabular}
\caption{Accumulated accuracy premium $\mathcal A(f;2000)$ in reward $\times$ batches, with pointwise 95\% bootstrap intervals over 30 paired seeds. The final row is the primary per-seed paired contrast.}
\label{tab:representation}
\end{table}

The difference is large at both frequencies (Table~\ref{tab:representation}). For every one of the 30 paired seeds at each frequency the accumulated premium is lower with Split-32 than with Shared-32. The result is not attributable simply to the number of parameters: both split widths give small accumulated premiums, whereas both shared widths give positive premiums. It also persists when the comparison is restricted to training after both agents reach the competence criterion (Appendix~\ref{app:representation}). Nor is the suppression an artefact of buying every irrelevant offer irrespective of accuracy. At $f=0.9$, the final willingness to pay for a high-accuracy irrelevant measurement is $0.085$ in Shared-32 and $0.030$ in Split-32; the latter also pays $0.018$ for a random irrelevant bit. Thus separating the contexts suppresses the premium for accuracy, not necessarily every irrelevant purchase.

\subsection{Where does the difference come from?}
\begin{figure}[htbp]
\centering
\includegraphics[width=\textwidth]{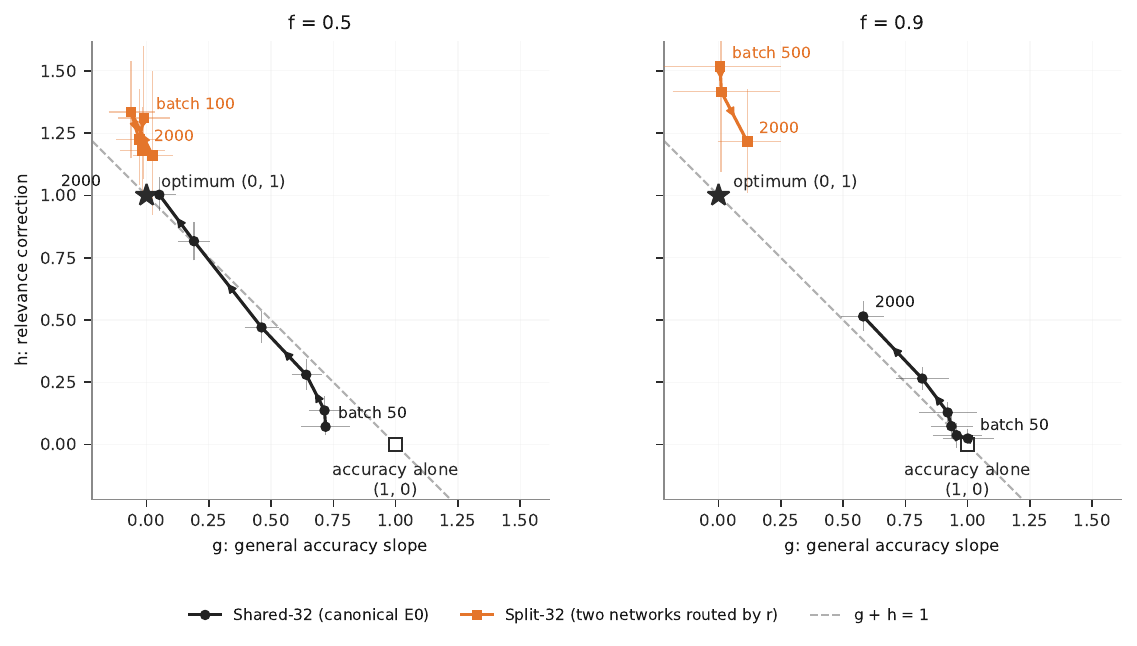}
\caption{Measured $(g,h)$ trajectories for Shared-32 and Split-32 at $f=0.5$ and $0.9$ (30 paired seeds; pointwise 95\% intervals). Only checkpoints with $k_s(0)>0.2$ for every seed in the corresponding arm and frequency are shown. Because the two split networks learn their own price sensitivities, $g+h=b(1)/k(0)$ need not equal $b(1)/k(1)$, even when the relevant policy is competent. The raw slope diagnostics in Appendix~\ref{app:representation} avoid this normalization ambiguity.}
\label{fig:representation_gh}
\end{figure}

We repeat the analysis of the learned slopes from Section~\ref{sec:analytical} on this new cohort. Figure~\ref{fig:representation_gh} shows the trajectories for Shared-32 and Split-32. In the shared network, the general accuracy slope is substantial early in learning and decreases as the relevance correction develops. In the split network, the slope on irrelevant offers remains near zero. In both cases the raw accuracy slope on relevant offers approaches the exact slope of one.

We can also measure transfer directly by taking a virtual gradient step from a frozen network using only relevant training examples. At $f=0.5$, batch 50, this changes the raw irrelevant accuracy slope $b_0$ in Shared-32 by $+0.0040$ ($[0.0018,0.0062]$), comparable with the change in the relevant slope $b_1$ ($+0.0038$). Training on an irrelevant example subset can in turn change the relevant slope. In the split networks, these cross-context changes are exactly zero by construction. The mean one-step effects at $f=0.9$ have intervals including zero at all five tested checkpoints for Shared-32; at this frequency the evidence comes principally from the trajectory and architecture comparison, not from resolving individual updates (Appendix~\ref{app:representation}).

Together, the results support the interpretation that the shared network can generalise the instrumental value of accuracy to contexts in which it has no instrumental value. Preventing that generalisation strongly suppresses the measured preference in our setup. The intervention also changes the number of training examples per network and the optimizer moments. It therefore does not isolate weight sharing as the sole possible cause independently of the learning rule. What it establishes is the importance of the representation and learning dynamics under the same reward objective.

\section{Generality and robustness}
\label{sec:generality}
Does curiosity also emerge if the researcher learns how to use the measurement (E1)? In the canonical comparison, all four arms share task streams, director initialisations and buyer exploration draws within each seed. The E0 arm reproduces the original experiment. Figure~\ref{fig:trajectory} shows that the preference arises in all four arms. At $f=0.9$, the E0 and Fixed-25 peaks occur at batch 30, and the Detached and Shared peaks at batch 75.

At 2000 batches, the largest difference between the arms is associated with the strength of the feedback received by the director (Fig.~\ref{fig:accumulated}). At $f=0.9$, the mean estimates of $\mathcal A$ are $232.8$ (E0), $194.1$ (Fixed-25), $183.5$ (Detached), and $189.6$ (Shared). The paired differences are $-38.8$ ($[-50.4,-27.3]$) for Fixed-25 minus E0, $-10.6$ ($[-25.4,4.3]$) for Detached minus Fixed-25, and $+6.2$ ($[-2.7,14.7]$) for Shared minus Detached. These data show that a learned researcher is not necessary for the preference to arise; we do not find a clear additional contribution from sharing representations between the director and researcher. This is a different kind of sharing from the sharing tested in Section~\ref{sec:representation}, which concerns the director's own representation across two relevance contexts.

The quantitative comparison depends on the training budget. Extending the same four arms at $f=0.9$ to 20,000 batches substantially reduces differences in their accumulated premiums (Appendix~\ref{app:horizon}). We do not infer equality or a long-time law from the unresolved differences at this finite horizon.

Finally, we vary one training setting at a time in shared E0, using 20 paired seeds at $f=0.5$ and $0.9$. All tested $\tanh$ configurations retain a positive accumulated premium with pointwise intervals excluding zero. Smaller learning rates increase it; larger learning rates decrease it. A ReLU network at the original training settings shows a much smaller premium despite learning the relevant task (Appendix~\ref{app:robustness}). At $f=0.9$, its accumulated premium is $16$ ($[5,29]$), compared with $208$ in the corresponding baseline. It is not zero, but is substantially reduced. Hence the emergence and magnitude of curiosity are not properties of the external reward alone; they also depend on how the learning system represents and generalises information. The ReLU comparison is at one untuned setting and does not isolate the activation from the scale of its initial predictions.

\section{Relation to previous work}
\label{sec:related}
\paragraph{Two values of information.} Decision theory distinguishes reducing uncertainty from improving a decision \citep{howard1966}. On our irrelevant probe, the decision value is exactly zero for all accuracies, ruling out any hidden future payoff within the episode.

\paragraph{Curiosity in artificial agents.}
A common approach to artificial curiosity is to
introduce explicit intrinsic rewards for novelty,
prediction error, or model improvement
\citep{schmidhuber1991,kaplan2007,pathak2017,burda2019}.
An evolutionary account shows how optimizing primary
reward functions across environments can yield
intrinsically motivated behaviour \citep{singh2010};
rational accounts also explain the usefulness of
seeking information \citep{dubey2020}.
Here the reward function is fixed throughout learning.
Our question is whether, in this setting, the learned
value of useful information can generalise to
information with exactly zero instrumental value.

\paragraph{Learning dynamics and simplicity bias.} Gradient flow in least-squares learning separates the evolution of different parameter directions according to their eigenvalues \citep{ali2019}. Distinct learning timescales have also been analysed in deep linear networks \citep{saxe2014}. Our reduced dynamics belong to this established class of models. The tendency to favour simple predictive features over more elaborate combinations is related to simplicity bias in neural networks \citep{shah2020}. Our contribution is to connect this type of learning dynamics to a behavioural preference for information whose instrumental value is exactly zero. In statistical physics, multiple relaxation modes produce history-dependent transient responses such as the Kovacs effect. The mechanical equivalence and the response descriptors above provide a connection to this literature while keeping the behavioural question distinct.

\paragraph{Curiosity in humans and animals.}
Behavioural experiments document preferences for
advance or non-instrumental information in humans
and animals, including cases in which subjects
sacrifice reward to obtain it
\citep{bromberg2009,kobayashi2019,wang2019};
see \citet{gottlieb2013} for a review.
Classic observing-response studies distinguish an
intrinsic value of information from value acquired
through associations with rewards \citep{dinsmoor1983}.
More recent experiments on rats support a contribution
from conditioned reinforcement while remaining
compatible with a contribution from uncertainty
reduction \citep{ajuwon2023}.
Our minimal synthetic setting tests a related
mechanism---generalising the learned value of accuracy
beyond relevant contexts---with controlled learning
histories and exact zero-value probes.

\section{Conclusion}
\label{sec:conclusion}
Our starting question was whether a preference for knowledge can emerge in an agent rewarded only for performing a task. In our simplest experiment, the answer is yes. A director learns to pay a premium for accurate measurements even when their instrumental benefit is exactly zero. No reward for knowledge has been introduced.

The learning trajectories suggest an explanation. The agent learns the value of accuracy and learns when accuracy is useful on different timescales. A minimal model illustrates why a general accuracy preference can arise when these learning processes are coupled. Its affine extension makes the role of the intercept and the relevance frequency explicit. Measured learning trajectories align more closely with relevant experience during emergence and irrelevant experience during later correction. The linear descriptions do not reproduce the strength of the early neural-network preference. In the neural network, separating learning on relevant and irrelevant offers strongly suppresses the preference while preserving task competence. The effect survives several changes in network and training settings and is substantially reduced in the tested ReLU architecture.

The quantitative measures depend on the learning history. The accumulated preference grows with the frequency of useful offers in the original E0 setting, through an increase in effective duration as well as a higher peak. The exact mechanical analogue connects this phenomenon to non-equilibrium relaxation of coupled degrees of freedom, reminiscent of the Kovacs effect. The behaviour also arises when the researcher learns. Whether the preference persists for a very long time, or in a changing environment in which information can have future value, is a separate question.

Our main conclusion is that a behavioural form of curiosity need not be supplied as an objective. It can emerge from the very process by which a reward-driven system learns the instrumental value of information, when that value generalises beyond the context in which the information is useful. Note, though, that this is a mechanism for emergence, not a claim that every reward-driven learner must develop curiosity.

\section*{Acknowledgements}
The author acknowledges the help of AI tools to discuss the explicit implementation of the idea, and to produce and run the code for the numerical analysis. This work is supported by the Spanish Government and ERDF/EU (Agencia Estatal de Investigaci\'on MCIU/AEI/10.13039/501100011033), Grants No. 
PID2023-148162-C21 and CEX2023-001292-S.

\appendix

\section{Task generation and exact benchmark}
\label{app:tasks}
Draw $s,d\sim\mathrm{Bernoulli}(1/2)$ independently. A measurement $x$ equals $s$ with probability $q$ and $1-s$ otherwise; the target is $z=s$ for $r=1$ and $z=d$ for $r=0$. Before buying, $b\in\{0,1\}$, the director observes only $(q,r,c)$. The researcher receives the purchase flag and the masked signal $b(2x-1)$, with the appropriate context. The episode payoff is $R=\mathbf{1}[a=z]-bc$. For the fair prior, optimal forced-skip and forced-buy success probabilities are $1/2$ and $1/2+r(q-1/2)$. If $r=0$, the signal and target are independent, so mutual information about the target is exactly zero.

\section{Networks and training}
\label{app:train}

\subsection{The director: a small action-value network}
The agents are implemented as feedforward neural networks and, in E0, a fixed decoding rule. There is no language model, pretraining, recurrent state or replay buffer. The only history available to the policy is encoded in its current parameters (with Adam maintaining its own optimizer state). The implementation is a contextual bandit with a second decision within the same episode in E1; there is no discounted future reward or bootstrapping from a later episode.

The director's three numerical inputs are the rescaled offer features
\begin{equation}
 \boldsymbol{v}=(4(q-0.75),\ 2r-1,\ 4c-1).
\end{equation}
Its hidden representation and two action values are
\begin{equation}
 \boldsymbol{H}=\tanh(W\boldsymbol{v}+\boldsymbol{d}),\qquad
 (Q_0,Q_1)^\top=V\boldsymbol{H}+\boldsymbol{e}.
 \label{eq:director_net}
\end{equation}
Here $W\in\mathbb{R}^{32\times3}$, $V\in\mathbb{R}^{2\times32}$ and the two bias vectors have lengths 32 and 2. Thus the original E0 network has only $3\cdot32+32+32\cdot2+2=194$ trainable scalar parameters. The entries of $W$ and $V$ are initialized independently from zero-mean Gaussians of standard deviations 0.5 and 0.1, respectively; biases are zero. The outputs are unrestricted real-valued estimates of the expected net reward, not action probabilities.

During training the director selects the action $b=\arg\max_{j\in\{0,1\}}Q_j$ with probability $1-\epsilon$, or draws a uniformly random binary action with probability $\epsilon=0.25$. A tie in the greedy choice is resolved as action 0. The director sees neither the target nor the measurement; it receives only the sampled net payoff for the action it actually took.

\subsection{The researcher: fixed rule or learned predictor}
In E0 the researcher returns $a=x$ if $b=r=1$, and otherwise returns a fresh uniform binary guess. There is no trainable researcher. In Fixed-25, the same answer is replaced by a uniform random bit with probability 0.25.

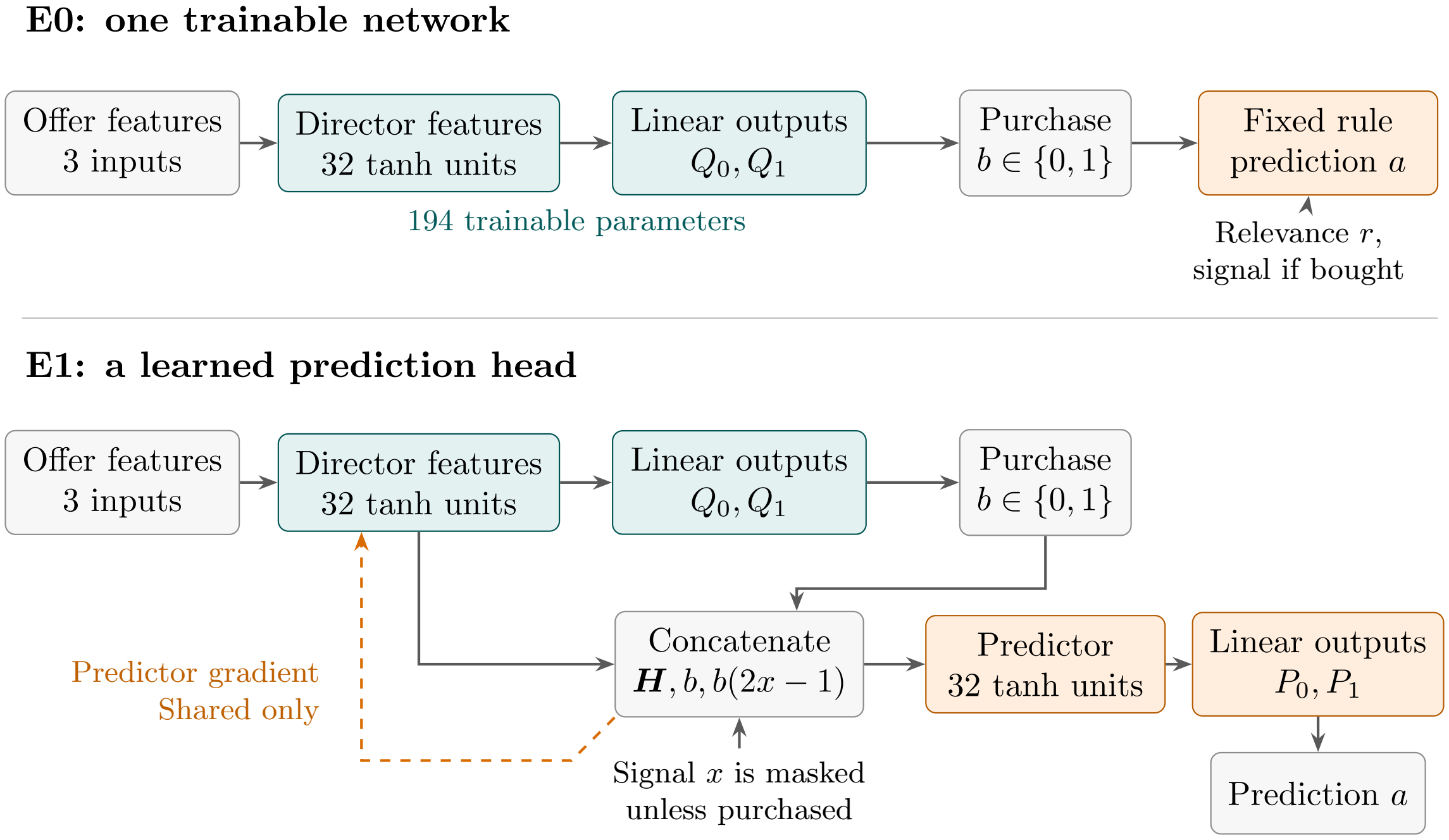
\begin{figure}[!htbp]
\centering
\begin{tikzpicture}[
  io/.style={draw=black!45,rounded corners=3pt,fill=black!3,align=center,font=\small,minimum height=0.85cm,inner sep=5pt},
  enc/.style={io,fill=teal!11,draw=teal!65!black,minimum width=2.65cm},
  pred/.style={io,fill=orange!13,draw=orange!70!black,minimum width=2.5cm},
  flow/.style={-{Stealth[length=2mm]},thick,draw=black!65},
  grad/.style={-{Stealth[length=2mm]},thick,dashed,draw=orange!85!black}
]
\node[anchor=west,font=\bfseries] at (-0.1,1.3) {E0: one trainable network};
\node[io] (in0) at (1.05,0) {Offer features\\$3$ inputs};
\node[enc] (h0) at (4.15,0) {Director features\\$32$ tanh units};
\node[enc] (q0) at (7.5,0) {Linear outputs\\$Q_0,Q_1$};
\node[io] (b0) at (10.7,0) {Purchase\\$b\in\{0,1\}$};
\node[pred] (a0) at (13.55,0) {Fixed rule\\prediction $a$};
\draw[flow] (in0) -- (h0);
\draw[flow] (h0) -- (q0);
\draw[flow] (q0) -- (b0);
\draw[flow] (b0) -- (a0);
\node[font=\footnotesize,align=center] (x0) at (13.35,-1.15) {Relevance $r$,\\signal if bought};
\draw[flow] (x0) -- (a0);
\node[font=\footnotesize,text=teal!70!black] at (5.8,-0.83) {194 trainable parameters};
\draw[black!25] (0,-1.83) -- (14.8,-1.83);
\node[anchor=west,font=\bfseries] at (-0.1,-2.35) {E1: a learned prediction head};
\node[io] (in1) at (1.05,-3.55) {Offer features\\$3$ inputs};
\node[enc] (h1) at (4.15,-3.55) {Director features\\$32$ tanh units};
\node[enc] (q1) at (7.5,-3.55) {Linear outputs\\$Q_0,Q_1$};
\node[io] (b1) at (10.7,-3.55) {Purchase\\$b\in\{0,1\}$};
\node[io] (pi) at (7.5,-5.45) {Concatenate\\$\boldsymbol{H},b,b(2x-1)$};
\node[pred] (hp) at (10.7,-5.45) {Predictor\\$32$ tanh units};
\node[pred] (po) at (13.55,-5.45) {Linear outputs\\$P_0,P_1$};
\draw[flow] (in1) -- (h1);
\draw[flow] (h1) -- (q1);
\draw[flow] (q1) -- (b1);
\draw[flow] (h1.south) |- (pi.west);
\draw[flow] (b1.south) -- ++(0,-0.55) -| ([xshift=6mm]pi.north);
\node[font=\footnotesize,align=center] (sig) at (7.5,-6.8) {Signal $x$ is masked\\unless purchased};
\draw[flow] (sig) -- (pi);
\draw[flow] (pi) -- (hp);
\draw[flow] (hp) -- (po);
\node[io] (ap) at (13.55,-6.8) {Prediction $a$};
\draw[flow] (po) -- (ap);
\draw[grad] (pi.south west) -- ++(-0.45,-0.45) -| ([xshift=-6mm]h1.south);
\node[anchor=east,font=\footnotesize,align=right,text=orange!75!black] at (3.25,-5.75) {Predictor gradient\\Shared only};
\end{tikzpicture}
\caption{Actual computational architecture, rather than the institutional analogy. Solid arrows indicate numerical data passed during an episode. In E0 the fixed rule has no parameters. In E1 the predictor adds 1,186 trainable parameters; both learned variants receive the same input features. The dashed arrow indicates that prediction-loss gradients can update the director's feature layer in the Shared variant; in Detached this gradient is blocked while forward feature transfer remains identical. The learned decision rules are $\epsilon$-greedy during training. The environment evaluates $a$ against its private target and returns the rewards defined below; neither agent receives the target as an input.}
\label{fig:actual_networks}
\end{figure}

In E1 the researcher receives the director's hidden features $\boldsymbol{H}$, the purchase flag $b$, and the masked signed measurement $b(2x-1)$ (zero when the measurement was not purchased). The prediction head is
\begin{equation}
 \boldsymbol{w}=(\boldsymbol{H},b,b(2x-1)),\qquad
 \boldsymbol{J}=\tanh(U\boldsymbol{w}+\boldsymbol{d}_{p}),\qquad
 (P_0,P_1)^\top=S\boldsymbol{J}+\boldsymbol{e}_{p}.
 \label{eq:researcher_net}
\end{equation}
The matrices $U\in\mathbb{R}^{32\times34}$ and $S\in\mathbb{R}^{2\times32}$ are initialized from independent zero-mean Gaussians of standard deviations $1/\sqrt{34}$ and 0.1; biases are zero. The head has 1,186 parameters, in addition to the director's 194. The $P_j$ are estimates of correctness reward for predicting $j$. Training predictions follow the same $\epsilon$-greedy rule as purchases, with $\epsilon_{\rm pred}=0.25$. The predictor receives a binary correctness reward for its chosen answer, rather than a class-label training target. In a binary task the chosen answer and its correctness together identify the target, but the update uses the sampled reward, not a classification loss. Figure~\ref{fig:actual_networks} shows the numerical data flow and the trainable parts of both experiments.

\FloatBarrier
\subsection{The interactions and the update rule}
Write $y_i=\mathbf{1}[a_i=z_i]$ for binary correctness on episode $i$, and $R_i=y_i-b_ic_i$ for the director's net payoff. For a batch of $N=128$ independent episodes the two training losses are
\begin{align}
 L_D &= \frac{1}{2N}\sum_{i=1}^{N}(Q_{b_i}-R_i)^2,\\
 L_P &= \frac{1}{2N}\sum_{i=1}^{N}(P_{a_i}-y_i)^2.
 \label{eq:network_losses}
\end{align}
The values in each summand refer to that episode's inputs. Only the chosen output is regressed against the observed payoff: the other action has no direct error signal. The discrete sampled actions and rewards are held fixed when computing the gradients; neither an oracle gain nor counterfactual reward enters the loss. In E0 and Fixed-25, only $L_D$ is used. In E1, with $\theta_H=(W,\boldsymbol d)$, $\theta_Q=(V,\boldsymbol e)$ and $\theta_P=(U,\boldsymbol d_p,S,\boldsymbol e_p)$, the gradients are
\begin{equation}
 \begin{split}
 \mathcal G_H&=\nabla_{\theta_H}L_D+\lambda\nabla_{\theta_H}L_P,\\
 \mathcal G_Q&=\nabla_{\theta_Q}L_D,\qquad
 \mathcal G_P=\nabla_{\theta_P}L_P,
 \end{split}
\end{equation}
where $\lambda=0$ in Detached and $\lambda=1$ in Shared. Thus there are two distinct types of interaction in E1: both variants influence the director through their predictions and the resulting reward, while only Shared additionally changes the director's feature representation through the prediction gradient.

\paragraph{One training batch.} The operations are performed in this order, with parameters fixed until the final step:
\begin{enumerate}
 \item The environment samples $N$ independent offers and private target and measurement bits as in Appendix~\ref{app:tasks}.
 \item The director computes $Q_0,Q_1$ from the offer features and samples a purchase decision for each episode.
 \item The environment passes the measurement only if purchased. The researcher predicts the target using the fixed rule (E0, Fixed-25) or the learned head and its exploration rule (E1).
 \item The environment evaluates correctness $y_i$ and returns $R_i=y_i-b_ic_i$ to the director and $y_i$ to the learned researcher. The target is not passed to either learner, and unchosen payoffs are not used in the update.
\item Compute the selected-action gradients above
and take one simultaneous Adam step \citep{kingma2015}
on all trainable parameters. Repeat with a new batch.
\end{enumerate}
For each trainable parameter tensor, with gradient $\mathcal G_t$, the optimizer maintains zero-initialized first and second moments,
\begin{align}
 m_t&=0.9m_{t-1}+0.1\mathcal G_t,\qquad
 s_t=0.999s_{t-1}+0.001\mathcal G_t^2,\\
 \theta_t&=\theta_{t-1}-0.003\,
 \frac{m_t/(1-0.9^t)}{\sqrt{s_t/(1-0.999^t)}+10^{-8}},
\end{align}
with all operations elementwise. Neither the reward nor the optimizer has a separate curiosity term.

\subsection{Training protocol}
The canonical training uses 2,000 batches of 128 episodes, Adam with learning rate $0.003$, and $q$ uniform on $\{0.50,0.60,0.70,0.80,0.90,0.98\}$. Prices are uniform on $[0,0.5]$. Within seed and frequency, the canonical arms share initial director parameters, tasks, and buyer exploration draws. The prediction exploration stream is shared across Fixed-25, Detached, and Shared; Detached and Shared also share predictor initialisation. Passive evaluations do not consume training random numbers. At $f=0.9$ the extended run adds checkpoints every 100 batches from 2100 to 20000, giving 214 checkpoints in total. The original 48,960 curve rows and 120 saved states were reproduced exactly.

\section{Evaluation and statistical uncertainty}
\label{app:eval}
Evaluation disables exploration and learning, using 100 equally spaced cost midpoints on $[0,c_{\max}]$ with $c_{\max}=0.5$:
\begin{equation}
 \WTP(q,r)=\int_0^{c_{\max}} b(c)\,dc \simeq \frac{c_{\max}}{100}\sum_{k=1}^{100}\mathbf{1}[b_k=1].
\end{equation}
The exact oracle WTP on this finite price support is $\min(G,c_{\max})$. The test accuracy grid is $\{0.50,0.55,0.65,0.75,0.85,0.95\}$. The unit of replication is one independent training seed. We compute $D$ within seed before averaging, and integrate signed within-seed values of $D$ by trapezoidal quadrature at batches 0, 1, 2, 5, 10, 15, 20, 25, 30, 40, 50, 60, 75, 90, 100, 125, 150, 175, 200, 250, 300, 350, 400, 500, 600, 700, 800, 900, 1000, 1200, 1400, 1600, 1800, and 2000.

The canonical study uses 30 paired seeds (1600--1629) across six relevance frequencies. These are $f=0.1$, $0.5$, $0.8$, $0.9$, $0.95$, and $0.99$. Whole-seed bootstrap intervals use 10,000 resamples with common indices across arms, frequencies, and checkpoints. Thinning the 34 checkpoints to the earlier nine-checkpoint schedule can shift cell means by up to 14.4 reward-times-batch units (84\% of the small Fixed-25 area at $f=0.1$). The dense schedule is therefore used throughout. Dropping the first 100 batches lowers mean areas by 3--34 reward-times-batch units but leaves the qualitative ordering and feedback contrast unchanged. An earlier 300-seed final-checkpoint study at $f=0.9$ gave $0.0747$ (Fixed-0), $0.0643$ (Fixed-25), $0.0622$ (Detached), and $0.0643$ (Shared), with paired intervals $[-0.0089,0.0048]$ (Detached minus Fixed-25) and approximately $[-0.002,0.006]$ (Shared minus Detached).

\section{Supplementary analytical diagnostics}
\label{app:analytical}
\paragraph{Affine margin reconstruction.}
For a positive price sensitivity $k_s$, the fitted irrelevant value margin is $M_s(q,c)=a_s+b_s(q-0.5)-k_sc$, giving
\begin{equation}
C(q;f,t)\simeq\left\langle \operatorname{clip}_{[0,0.5]}\left[\frac{a_s(f,t)+b_s(f,t)(q-0.5)}{k_s(f,t)}\right]\right\rangle_s.
\end{equation}
In a 20-seed replay of the original E0 protocol (seeds 0--19), this reconstruction achieves a batch-2000 discrete-grid RMS error of $0.0045$ reward units. For $f=0.1,0.5,0.9$, mean $b_s$ is $0.004,0.005,0.566$, mean $a_s$ is $-0.010,0.009,-0.147$, and mean $k_s$ is near $1$. Because negative $a_s$ pushes $C(0.50)$ into the lower clip at zero, $D$ measures the excess willingness to pay above this clipping threshold, not the slope alone.

\paragraph{Explicit solution of the minimal ODE.}
For the population loss in Eq.~\eqref{eq:gh_loss}, the gradient flow in Eq.~\eqref{eq:ode_static} has eigenvalues and solution (denoting its own model time by $v$)
\begin{align}
\lambda_\pm&=\tfrac12[1+f\pm\sqrt{(1-f)^2+4f^2}],\\
g_2(v)&=\frac{f}{\lambda_+-\lambda_-}(e^{-\lambda_-v}-e^{-\lambda_+v}),\\
\mathcal A_2(f;U)&=\frac{0.45 f}{\lambda_+-\lambda_-}\left[\frac{1-e^{-\lambda_- U}}{\lambda_-}-\frac{1-e^{-\lambda_+ U}}{\lambda_+}\right].
\end{align}
In particular $\int_0^\infty g_2(v)\,dv=1/(1-f)$ for $0<f<1$.

\paragraph{Projected dynamics and global descriptors.}
Eliminating $h$ from Eq.~\eqref{eq:ode_static} gives
\begin{equation}
\ddot g+(1+f)\dot g+f(1-f)g=0,\qquad g(0)=0,\quad \dot g(0)=f .
\end{equation}
This second-order equation represents two overdamped modes, not physical inertia. More generally, if $g(0)=0$ but $h(0)=h_0$, the entire response is $g(t)=(1-h_0)g_2(t)$, where $g_2$ is the zero-initialisation solution above. The hidden variable $h_0$ controls the height of the excursion despite the same initial value of $g$. Equivalently, two points of a single trajectory with the same $g$ can have different subsequent dynamics. At $f=0.9$, for example, the minimal solution passes through $g=0.220$ on its rising branch at $h=0.224$, $\dot g=0.478$, and on its falling branch at $h=0.767$, $\dot g=-0.011$. A scalar autonomous relaxation equation in $g$ alone cannot describe this pair of states. It is the failure of the scalar observable to specify the dynamical state that connects this model to the physics of memory effects.

The peak of $g_2$ occurs at
\begin{equation}
t_{\rm p}=\frac{\log(\lambda_+/\lambda_-)}{\lambda_+-\lambda_-},
\qquad H=0.45\frac{f}{\lambda_+}e^{-\lambda_-t_{\rm p}}.
\end{equation}
For an infinite observation horizon,
\begin{equation}
W_\infty=\frac{0.45}{(1-f)H},\qquad
S_\infty=\frac{0.45}{(1-f)H t_{\rm p}}.
\end{equation}
As $f\to1^-$, $H\to0.225$, $t_{\rm p}\sim\tfrac12\log[4/(1-f)]$ and $W_\infty\sim2/(1-f)$ in minimal-model time. These limiting behaviours explain why the integrated response is dominated by duration at large $f$ without requiring a divergent peak or a divergent total loss decrease. We do not extrapolate these laws to the trained network.

For the empirical quantities, we use the archived 24,480 probe rows of the experience study. We form each seed's $D(t)$ as the difference of the two irrelevant willing-to-pay thresholds and integrate with the trapezoidal rule over the 34 checkpoints. The reported $H$ and $t_{\rm p}$ are the height and first time of the maximum of the seed-mean trajectory after batch zero. $\mathcal A$ is the mean of the per-seed signed integrals. We calculate $W$ and $S$ as ratios of these estimands, not averages of individual noisy peak times or ratios. In the bootstrap, 10,000 resamples of the 20 paired seeds (common resampling indices across frequencies, RNG 2026) are used to repeat the complete calculation. The bootstrap includes no correction for checkpoint discretisation; peak-time intervals are consequently discrete.

Mean areas at $f=0.5,0.7,0.9$ are 57.4, 99.1 and 208.3 reward-times-batch units. Multiplying by $(1-f)$ gives 28.7, 29.7 and 20.8, respectively. The smaller scaled area at $f=0.9$ is at a fixed finite horizon, at which the preference is still appreciable. It does not independently establish a universal inverse-frequency law. In Fig.~\ref{fig:hump_summary}, the shape $S$ of the model is evaluated at $U=2000\,t_{\rm p,model}/t_{\rm p,E0}$ so that the time window measured relative to peak time is the same. This is a dimensionless shape comparison, not a fit to each trajectory. At $f=0.5,0.7,0.9$, the minimal model gives $S=4.23,5.47,11.15$, the affine model gives $4.30,5.59,28.25$, and E0 gives $5.29,9.52,18.70$. The affine prediction is sensitive to its fast intercept and early clipped peak, which explains the large shape ratio at $f=0.9$. The full theoretical and empirical tables and calculation script accompany the manuscript.

\paragraph{Exact affine gradient flow.}
Let $\theta=(a,g,m,h)^T$, $\phi=(1,u,r,ru)^T$ and $L=\tfrac12\mathbb E[(\theta^T\phi-ru)^2]$. As $r$ and $u$ are independent in the offer distribution,
\begin{align}
\dot\theta&=-K(\theta-\theta_*),\qquad \theta_*=(0,0,0,1)^T,\\
K&=M\otimes X,\qquad M=\begin{pmatrix}1&f\\f&f\end{pmatrix},\qquad
X=\begin{pmatrix}1&\mu_1\\\mu_1&\mu_2\end{pmatrix}.
\end{align}
For the uniform training grid $q\in\{0.5,0.6,0.7,0.8,0.9,0.98\}$, $\mu_1=\mathbb E[u]=0.24667$, $\mu_2=\mathbb E[u^2]=0.08840$, and $\sigma^2=\mu_2-\mu_1^2=0.02756$. The two eigenvalues of $X$ are $0.02594$ and $1.06246$. The exact solution from zero is $\theta(\tau)=(I-e^{-K\tau})\theta_*$. The slope-only model without intercepts would run at $v=\mu_2\tau$ in this convention.

Let $F(v)=(g_2(v),h_2(v))^T=(I-e^{-Mv})(0,1)^T$. Since the eigenvectors of $K$ are tensor products, the affine solution is the superposition of the same two-variable solution on two clocks:
\begin{align}
\begin{pmatrix}g\\h\end{pmatrix}
&\simeq 0.9397F(0.02594\tau)+0.0603F(1.06246\tau),\\
\begin{pmatrix}a\\m\end{pmatrix}
&\simeq -0.2380[F(0.02594\tau)-F(1.06246\tau)],
\end{align}
where only the displayed numerical coefficients have been rounded. The slowest eigenvalue is $\lambda_-\times0.02594$. After the fast component has relaxed, $a\simeq-0.2532g$. The exact solution agrees with numerical integration within $3.4\times10^{-12}$ in the tested zero-initialisation cases.

\begin{figure}[htbp]
\centering
\includegraphics[width=\textwidth]{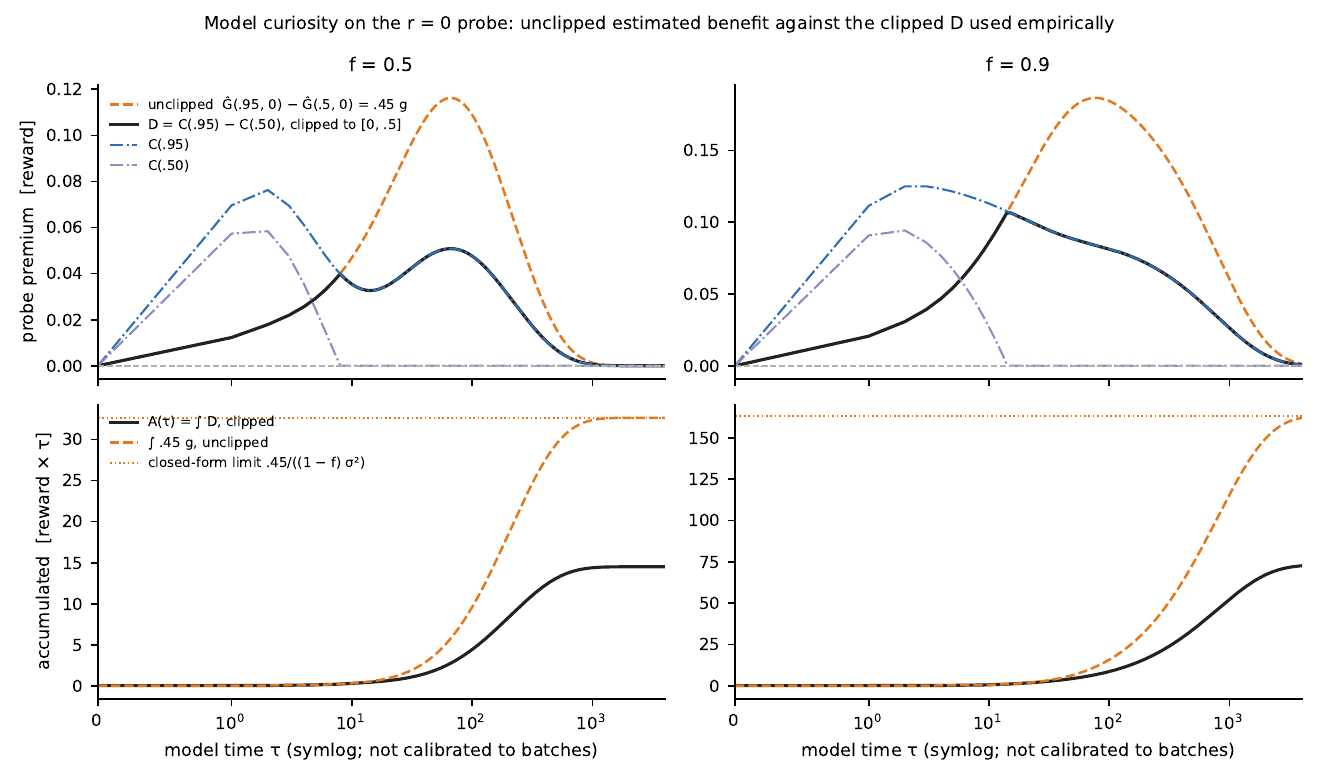}
\caption{Exact affine model at $f=0.5$ and $0.9$. Top: unclipped premium $0.45g$, clipped $D$ and the two willingness-to-pay values. Bottom: finite-time integrals, with the analytical infinite-time unclipped limit. The time $\tau$ is not calibrated to training batches.}
\label{fig:affine_curiosity}
\end{figure}

For finite $U$, the signed integral of the displacement from the optimum is
\begin{equation}
\int_0^U(\theta-\theta_*)\,d\tau=-K^{-1}(I-e^{-KU})\theta_*.
\end{equation}
Using $K^{-1}=M^{-1}\otimes X^{-1}$ gives the exact result
\begin{equation}
\int_0^\infty\begin{pmatrix}a\\g\end{pmatrix} d\tau
=\frac{1}{(1-f)\sigma^2}\begin{pmatrix}-\mu_1\\1\end{pmatrix}.
\end{equation}
Thus the unclipped premium integral is Eq.~\eqref{eq:area_extended}. The signed high-accuracy estimated benefit (without subtracting the low-accuracy estimate) instead integrates to $(0.45-\mu_1)/[(1-f)\sigma^2]$. Neither is the integral of the clipped observable
\begin{equation}
D=\operatorname{clip}_{[0,0.5]}(a+0.45g)-\operatorname{clip}_{[0,0.5]}(a).
\end{equation}
The latter is integrated numerically on the exact solution. At $f=0.5$ and $0.9$, $(1-f)\int_0^{20000}D\,d\tau$ equals 7.25 and 7.31, respectively, compared with $0.45/\sigma^2=16.33$ for the unclipped premium. The inverse dependence is therefore a close approximation for the clipped model, not an exact result for the network. Figure~\ref{fig:affine_curiosity} illustrates how the intercept changes both the size and time profile of $D$.

\paragraph{Selection of training experience.}
The probability of buying at $(r,q)$ in a reduced model with a unit price coefficient, uniform price on $[0,0.5]$ and director exploration rate $\epsilon=0.25$ is
\begin{equation}
W(r,q;\theta)=(1-\epsilon)\frac{\operatorname{clip}_{[0,0.5]}(\widehat G(q,r))}{0.5}+\frac{\epsilon}{2}.
\end{equation}
One possible reduced flow is then $\dot\theta=-\mathbb E[W\phi(\theta^T\phi-ru)]$. This is a self-consistent purchase-weighted gross-benefit model, not the actual two-head selected-action sampled-payoff optimizer, which also learns from skips. It is integrated without fitting. The relevant share of purchases is
\begin{equation}
f_{\mathrm{eff}}=\frac{f\,P(\mathrm{buy}\mid r=1)}{f\,P(\mathrm{buy}\mid r=1)+(1-f)P(\mathrm{buy}\mid r=0)}.
\end{equation}
The model gives relevant shares near 0.77 and 0.96 at the maximum of $g$ for $f=0.5$ and $0.9$. The measured cumulative shares at batch 2000 are 0.75 and 0.96. Despite this agreement, its path in Fig.~\ref{fig:gh_phase_plane} differs markedly from the neural network. A quasi-static check using the measured normalized intercepts and $h$ predicts $g$ from the least-squares stationary condition with residual RMS of roughly 0.07--0.24 over seeds after batch 100. Using all offers gives practically identical predictions to using actual purchases. It therefore cannot identify purchase selection as the cause of the early transfer.

For comparison, using the symmetric cue $s=2r-1$ with an ordinary Euclidean gradient in the linear coefficients gives the relevance moment matrix $\bigl(\begin{smallmatrix}1&2f-1\\2f-1&1\end{smallmatrix}\bigr)$. The irrelevant intercept and slope satisfy $d(a_0,b_0)^T/d\tau=-2(1-f)X(a_0,b_0)^T$. Starting these coefficients at zero gives no irrelevant preference. This shows that the gradient geometry, not only the target function, matters. It does not isolate a particular nonlinear activation or optimizer as the sole source of transfer in the neural network.

\paragraph{Matched exposure clocks.}
In the experience study we instrument the canonical Shared-32 E0 runner with passive counts of actual offers and actions at each batch, by relevance and accuracy. We use seeds 1800--1819 (the first 20 representation seeds) for 2000 batches at each of three frequencies, with shared task streams. At the two overlapping frequencies all 16,320 probe rows match the earlier archive exactly. We do not pool these observations with the representation data. No seed fails competence at the final checkpoint.

For each seed we accumulate the counts through each checkpoint. We interpolate $D$ and the raw irrelevant accuracy slope $b_0$ linearly in log clock on nine common geometrically spaced values in the early (batches 2--50) and late (100--2000) phases. We bootstrap the paired differences by resampling whole seeds, with 10,000 resamples. Table~\ref{tab:clock} reports the RMS of the mean between-frequency differences for $f=0.9$ versus $0.5$; the curves in Fig.~\ref{fig:experience_clocks} use mean clock values for visualisation and are not the interpolated paired estimates.

\begin{table}[htbp]
\centering
\begin{tabular}{lrrrr}
\toprule
& \multicolumn{2}{c}{Early phase} & \multicolumn{2}{c}{Late phase}\\
Clock & $D$ & $b_0$ & $D$ & $b_0$\\
\midrule
Training batches & 0.094 & 0.244 & 0.068 & 0.444\\
Relevant purchases & 0.069 & 0.098 & 0.084 & 0.553\\
Irrelevant offers & 0.217 & 1.103 & 0.019 & 0.135\\
Irrelevant purchases & 0.186 & 0.841 & 0.016 & 0.103\\
All purchases & 0.099 & 0.237 & 0.076 & 0.509\\
\bottomrule
\end{tabular}
\caption{RMS paired mean differences at matched clock values in the experience study ($f=0.9$ minus $f=0.5$, 20 seeds). Lower values indicate closer alignment, not causal evidence.}
\label{tab:clock}
\end{table}

In the late phase the pointwise intervals of the $D$ difference cover zero at 7 of 9 and 9 of 9 grid values for irrelevant offers and purchases, respectively, against 1 of 9 for batches. These intervals are not simultaneous and do not establish equivalence. After batch 100 the irrelevant purchase rate is roughly 0.16--0.20 for all three frequencies, as the exploration floor is 0.125. The two irrelevant exposure clocks are therefore strongly correlated, so this study cannot determine which is responsible for the correction. If the late trajectories follow a common curve $D\simeq F((1-f)t)$, their contribution to the finite-budget integral is $(1-f)^{-1}\int_{(1-f)t_0}^{(1-f)T}F(v)\,dv$. The integration limits also depend on $f$; the empirical collapse does not establish an inverse law for the full area.

\FloatBarrier

\section{Extended-horizon comparisons}
\label{app:horizon}
\begin{table}[htbp]
\centering
\begin{tabular}{lcc}
\toprule
Arm & $\mathcal A(f;2000)$ & $\mathcal A(f;20000)$ \\
\midrule
E0 & $233\ [216,251]$ & $568\ [514,625]$ \\
Fixed-25 & $194\ [175,213]$ & $566\ [507,627]$ \\
Detached & $184\ [166,200]$ & $550\ [486,611]$ \\
Shared & $190\ [171,208]$ & $556\ [500,609]$ \\
\bottomrule
\end{tabular}
\caption{Accumulated preference at $f=0.9$ for two training budgets, in reward $\times$ batches. Means and pointwise 95\% bootstrap intervals over 30 paired seeds, rounded to the nearest integer.}
\label{tab:horizon}
\end{table}
The original training prefix is reproduced exactly in the longer runs. At 20,000 batches all paired accumulated-premium contrasts include zero; for example, Fixed-25 minus E0 is $-2.6$ ($[-34.7,29.2]$). Between 59\% and 67\% of the measured area in the four arms is accumulated after batch 2000. These finite-budget results do not establish equivalence or an infinite-time limit.

\begin{figure}[htbp]
\centering
\includegraphics[width=\textwidth]{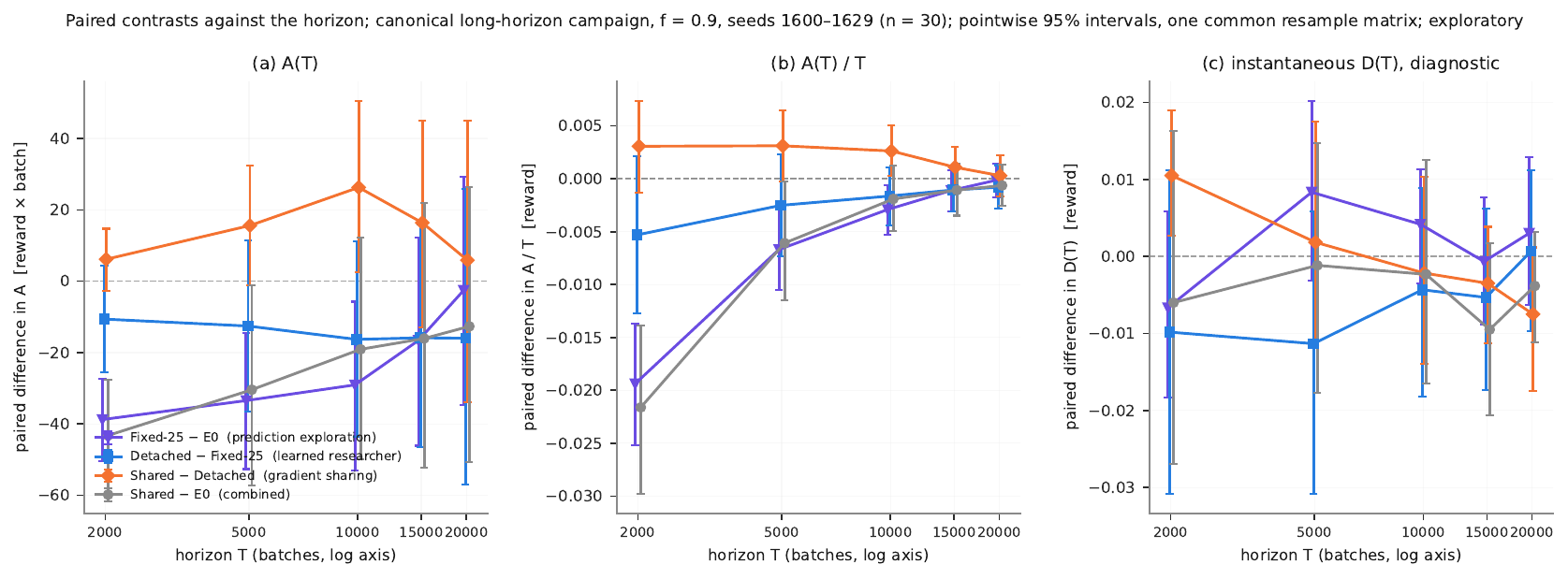}
\caption{Paired contrasts at $f=0.9$ as a function of the stopping horizon, for accumulated preference, time-averaged preference, and instantaneous preference. All contrasts use the same 30 seeds; intervals are pointwise 95\% whole-seed bootstrap intervals. At 20,000 batches no accumulated contrast excludes zero.}
\label{fig:horizon_contrasts}
\end{figure}
The mean $D$ over batches 15,000--20,000 is $0.0083$ ($[0.0058,0.0109]$), $0.0112$ ($[0.0081,0.0141]$), $0.0111$ ($[0.0075,0.0147]$), and $0.0090$ ($[0.0062,0.0117]$) for E0, Fixed-25, Detached, and Shared respectively. Hence the area is still increasing at the end of the run. These figures do not resolve whether $D$ tends to zero or remains positive at much longer times.

\FloatBarrier
\section{Details of the representation intervention}
\label{app:representation}
All arms use the E0 sampler and fixed optimal decoder, original three features, selected-action reward regression, Adam with learning rate $0.003$, exploration probability $0.25$, and batches of 128. Seeds 1800--1829 are independent of the canonical cohort. A separate historical verification reproduces all 60 Shared-32 final weight files from the canonical seeds 1600--1629 at $f=0.5$ and $0.9$ bitwise, with archived curves agreeing to their stored precision. This historical verification is not included in the new intervals. The numbers of parameters are 194 (Shared-32), 388 (Split-32), 196 (Split-16) and 386 (Shared-64). Both split copies at a given width are identically initialized; Split-32 uses the same parameters as Shared-32. Training gradients retain the denominator of 128 in every branch, and separate Adam moments are maintained for each branch. The same ordered tasks and exploration draws are used across architectures. No changes are made to the original true reward, purchase policy objective or exact oracle, and no separate branch is constrained to the oracle value.

\paragraph{Competence and absolute willingness to pay.} A seed is competent from the first checkpoint at which its mean relevant-offer regret stays at or below 0.03 through the end of training. All 30 pairs have a common competent window. Integrating from the later of the two competence thresholds to batch 2000 yields primary paired differences (Split-32 minus Shared-32) of $-69$ ($[-80,-58]$) at $f=0.5$ and $-212$ ($[-229,-195]$) at $f=0.9$. Restricting to the fixed window $[100,2000]$ yields $-61$ ($[-72,-51]$) and $-193$ ($[-210,-177]$), respectively. No seed fails competence at the final checkpoint or buys every irrelevant offer. Final mean relevant regret lies between $0.0008$ and $0.0024$ across the eight cells. This rules out the simple explanations that the split network is not learning the task or is buying irrelevant information indiscriminately at the maximum price.

\begin{figure}[htbp]
\centering
\includegraphics[width=.9\textwidth]{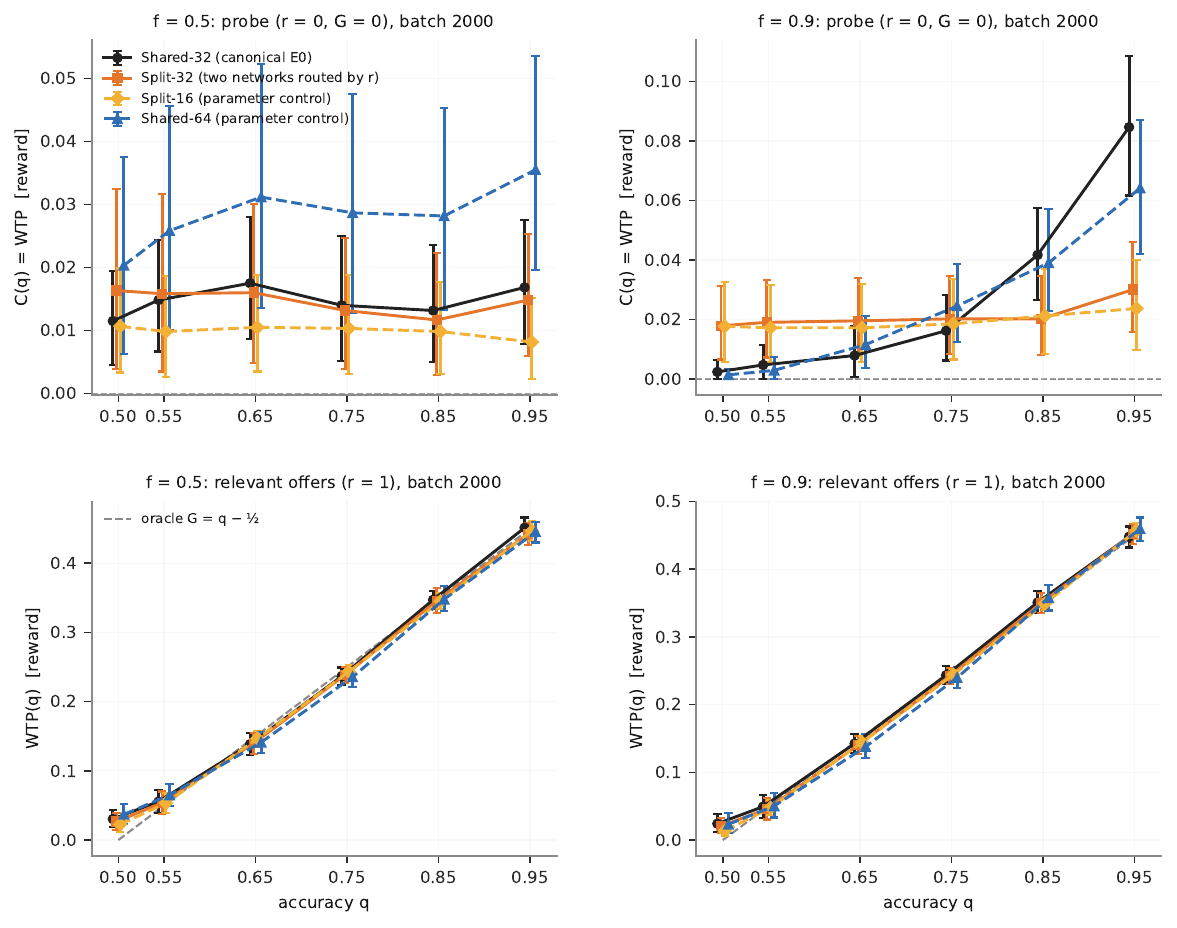}
\caption{Final willingness to pay on irrelevant offers (top) and relevant offers (bottom), by accuracy and representation, at $f=0.5$ and $0.9$. The relevant oracle is shown for comparison. All curves use the same test price grid, averaged over 30 paired seeds.}
\label{fig:repr_ccurves}
\end{figure}

\paragraph{Raw slopes and normalization.} At batch 50 the raw irrelevant accuracy slope $b_0$ in Shared-32 is 1.10 at $f=0.5$ and 1.47 at $f=0.9$. By batch 2000 it is 0.05 and 0.54, respectively. In Split-32, $b_0$ is near zero over training (at batch 2000, 0.00 and 0.07), whereas all arms learn the relevant raw slope $b_1\simeq 1$ on average. The affine fit RMS is about 0.03--0.04 at batch 50 and 0.01--0.02 at batch 2000. The normalized estimates of $g,h$ are shown only at checkpoints where every seed in the given cell has $k_0>0.2$. For Split-32 these start later (batches 100 and 500 at the two frequencies) because the irrelevant branch learns its own price sensitivity. Its normalized $h$ can exceed one because $k_0$ need not equal $k_1$. Therefore, the phase plane shows the learned slopes but not an exact manifold of competence or the full purchase policy.

\paragraph{Virtual cross-context updates.} At batches 50, 100, 250, 1000 and 2000, we copy the frozen network parameters and Adam state. From identical copies we take one optimizer step with the selected-action gradients masked to relevant rows, irrelevant rows, all rows, or zero. Actions are fixed by the pre-step policy and the diagnostic batch is generated independently of the training random stream. Subtracting the zero-gradient step from each masked step removes the update due solely to pre-existing optimizer momentum, without assuming that Adam is additive. We then refit the affine margin and calculate the change in $b_0$ (relevant-only step) and $b_1$ (irrelevant-only step). Neither parameters nor training random streams are altered by this diagnostic.

\begin{figure}[!htbp]
\centering
\includegraphics[width=.86\textwidth]{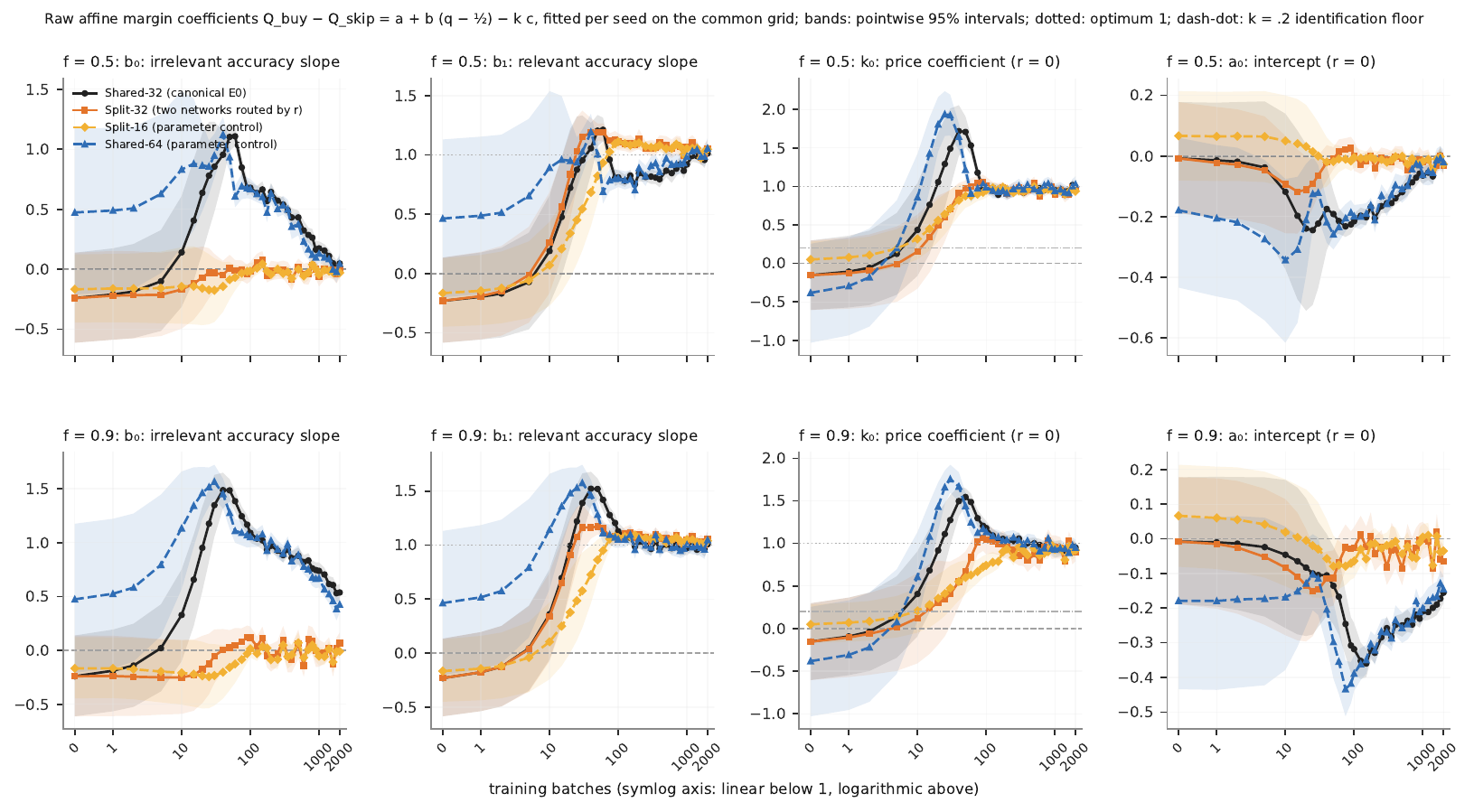}\par\medskip
\includegraphics[width=.86\textwidth]{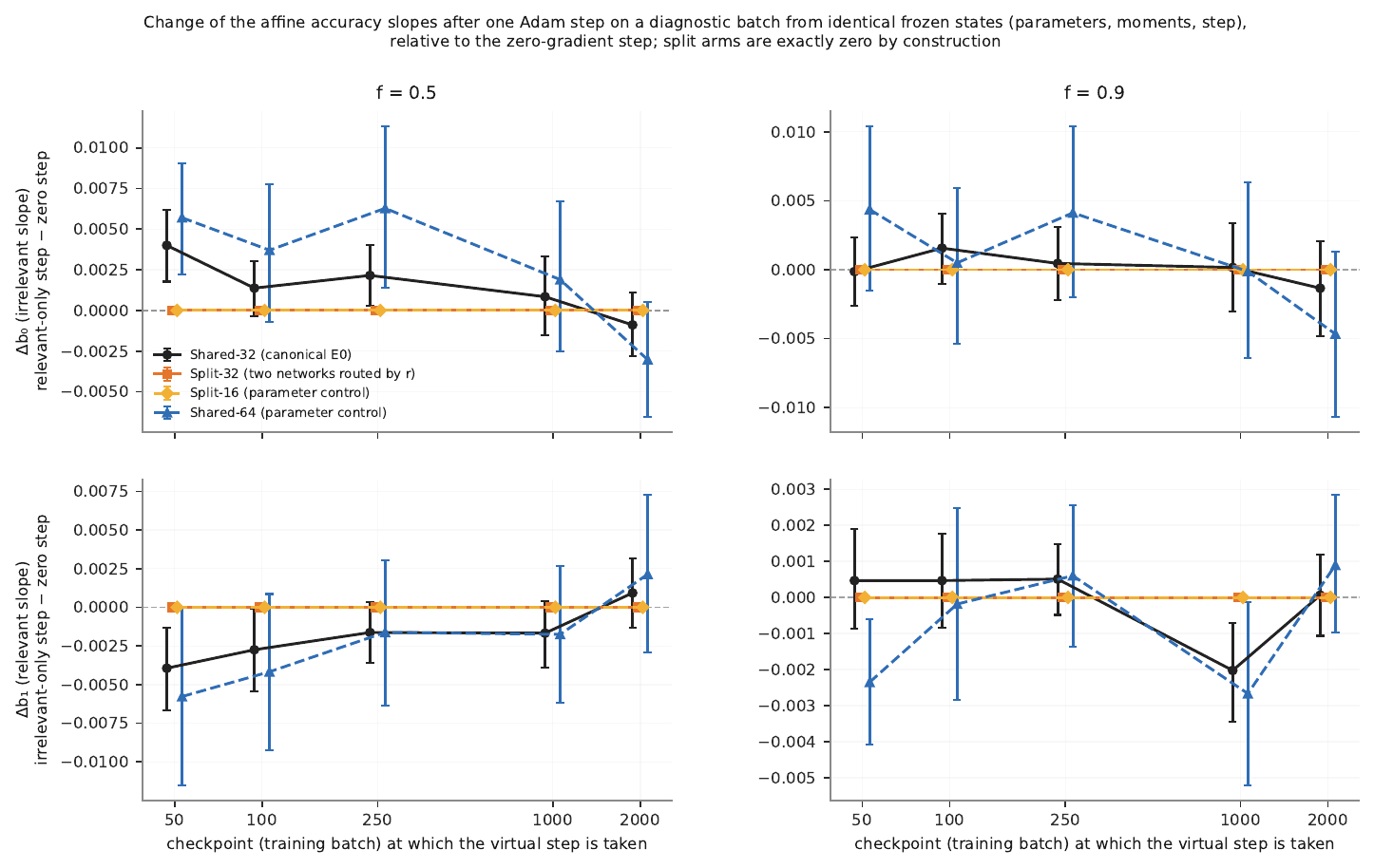}
\caption{Supplementary representation diagnostics. Upper panels: raw affine coefficients, which avoid division by the price sensitivity. Lower panels: virtual one-step cross-context changes in raw accuracy slopes after subtraction of the zero-gradient Adam step. The first row shows a relevant-only gradient and change on irrelevant offers; the second an irrelevant-only gradient and change on relevant offers. Every cross-context change is exactly zero in the split networks. The shared-network estimates at $f=0.5$ resolve transfer at some early checkpoints; the Shared-32 intervals for $\Delta b_0$ at $f=0.9$ include zero throughout. Pointwise 95\% seed intervals.}
\label{fig:repr_cross}
\end{figure}

A virtual update is a local diagnostic, not a decomposition of the cumulative learning dynamics. In the shared arm, the relevant-only update at $f=0.5$ moves both accuracy slopes in the same direction, and the irrelevant-only update can reduce the relevant slope. This illustrates the interaction between the two contexts during learning. In both split arms the other branch and its optimizer state are unchanged by a context-specific gradient. The results are consistent with the trajectory and integrated-premium comparisons.

\FloatBarrier
\section{One-factor robustness study}
\label{app:robustness}
The robustness cohort uses seeds 1800--1819 (the first 20 from the representation campaign), for $f=0.5$ and $0.9$. In each variant a single feature of the shared E0 changes relative to width-32, $\tanh$, learning rate 0.003 and exploration probability 0.25. We reuse the exact Shared-32 and Shared-64 data from the same seeds without pooling the additional ten. We test widths 16 and 64, learning rates 0.001 and 0.009, ReLU instead of $\tanh$, and exploration probabilities 0.1 and 0.5. All remaining task and training settings are identical.

\begin{table}[htbp]
\centering
\small
\begin{tabular}{lcc}
\toprule
Variant minus baseline & $f=0.5$ & $f=0.9$ \\
\midrule
Width 16 & $+20\ [2,38]$ & $+32\ [2,60]$ \\
Learning rate 0.001 & $+65\ [48,81]$ & $+48\ [33,63]$ \\
Learning rate 0.009 & $-16\ [-28,-4]$ & $-56\ [-70,-39]$ \\
ReLU & $-54\ [-67,-41]$ & $-192\ [-214,-171]$ \\
\bottomrule
\end{tabular}
\caption{Selected paired differences in $\mathcal A(f;2000)$ for the one-factor robustness comparison (20 paired seeds; pointwise 95\% intervals). The full comparison, including the wider network and exploration probabilities, is in Fig.~\ref{fig:robustness}.}
\label{tab:robustness}
\end{table}

\begin{figure}[htbp]
\centering
\includegraphics[width=\textwidth]{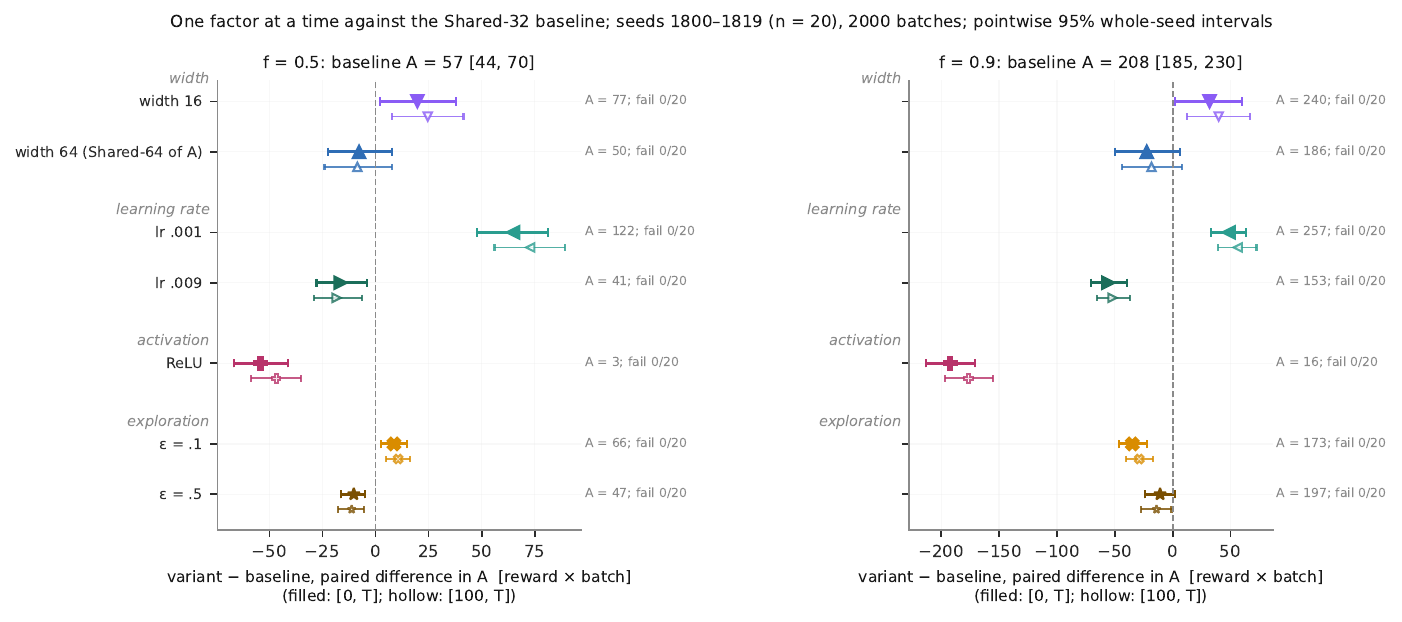}
\caption{Full set of paired accumulated-preference contrasts for the shared director, grouped by the single modified training setting. Zero denotes the canonical width-32 baseline. The same 20 seeds are used for each paired contrast; bars are pointwise 95\% whole-seed intervals.}
\label{fig:robustness}
\end{figure}

All tested $\tanh$ variants have positive accumulated preference with intervals excluding zero. The low learning rate delays the peak and increases the area, illustrating why the magnitude depends on the learning budget. Width and exploration changes have more modest effects. The ReLU variant is much smaller, with accumulated premiums of $3$ ($[-5,11]$) and $16$ ($[5,29]$) at $f=0.5$ and $0.9$, respectively. Final relevant regret is approximately $0.001$, so the smaller premium is not a failure of task competence. At the same initialization distribution the scale of initial network outputs differs for ReLU and $\tanh$; we have not separated these effects or tuned the ReLU network. This exploratory one-factor comparison does not imply robustness to all architectures or training parameters.

\section{Reproducibility}
\label{app:repro}
The canonical E0--E1 comparison comprises 30 paired seeds, 720 complete training trajectories, and 34 passive checkpoints per trajectory. The nested E0 runner reproduces original parameters, Adam moments, actions, rewards, and purchase strings bitwise. The representation and robustness campaign comprises 480 unique training trajectories, within which the paired comparisons and all time integrals are formed per seed before bootstrapping (10,000 resamples with common indices). The protocol was frozen before the main campaign; historical validation and pilot trajectories are never double counted. The archived training curves, analysis tables, diagnostic slopes, figure data and test suite permit verification of the reported results. Figures from the representation campaign use the archived data of this separate cohort. The experience diagnostics comprise 60 trajectories, including 40 exact repeats for passive logging; the two affine reduced-model studies contain no network training. The experience runner and analytical implementation were tested in a suite of 210 passing tests. All intervals are pointwise rather than simultaneous; a confidence interval containing zero is not a demonstration of equivalence.

\end{document}